\documentclass[letterpaper, 10 pt, conference]{ieeeconf}  
\IEEEoverridecommandlockouts  
\usepackage{url}

\usepackage{hyperref}
\hypersetup{
    colorlinks=true,
    linkcolor=blue,
    filecolor=magenta,      
    urlcolor=cyan,
    pdftitle={Overleaf Example},
    pdfpagemode=FullScreen,
    }

\usepackage[normalem]{ulem}
\usepackage{color}

\newcommand{\edit}[1]{{\color{black} #1}}
\usepackage{bbm}
\usepackage{dsfont}

\usepackage{amsmath}
\usepackage{amssymb}
\usepackage{amsthm}
\usepackage{cite}
\usepackage{graphicx}
\usepackage{macro}
\usepackage{array}
\usepackage[ruled,linesnumbered,noend]{algorithm2e}
\usepackage{amsthm}
\theoremstyle{plain}
\newtheorem{example}{Example}
\newtheorem{proposition}{Proposition}

\title{
Space-Time Robustness and Synthesis for Event-Based Signal Temporal Logic 
}

\author{Bo-Ruei Huang and Hadas Kress-Gazit
\thanks{ 
 B. Huang and H. Kress-Gazit are with Sibley School of Mechanical and Aerospace Engineering, Cornell University, Ithaca, NY, 14853 USA. e-mail: \{bh574,hadaskg\}@cornell.edu. 
 }
}

\begin{document}

\maketitle              

\begin{abstract}
Control synthesis from high-level specifications enables robots to perform complex, time-dependent tasks. When the tasks are given as Signal Temporal Logic (STL) specifications, we can further reason about the spatial or temporal robustness of the resulting robot behavior. 
This paper presents two contributions; first, we introduce \textit{space-time robustness}, a generalized robustness measure that unifies and extends spatial and temporal robustness, allowing users to prioritize spatial, temporal, or combined aspects for different parts of a task. We compare this new notion of robustness to other robustness definitions in the literature. 
Second, building on this new robustness definition, we provide a control synthesis algorithm for Event-based STL (EvSTL), which incorporates uncontrollable events and moving obstacles. We demonstrate \edit{our algorithms in simulations and with a physical robot.} 


\end{abstract}
%

\section{Introduction}
High-level specifications enable complex robot behaviors by providing mathematical formalisms for capturing tasks that combine liveness requirements (``something good will eventually happen") with safety guarantees (``nothing bad will happen"), and reactivity to the environment. Temporal logic specifications have been shown to be broadly applicable across robotics (e.g.,\cite{filippidis_decentralized_2012, kloetzer_temporal_2007, loizou_automatic_2004, kress-gazit_synthesis_2018}). Recent work has focused on control synthesis for metric interval temporal logic (MITL) and signal temporal logic (STL), defining robot behaviors over explicit time intervals~\cite{gundana_event-based_2022, lindemann_reactive_2022, linard_real-time_2023, balakrishnan_motion_2024}.

STL is evaluated over continuous signals (e.g., robot trajectories) and is defined using predicates over these signals. Each predicate is associated with a predicate function that is used to map a signal to a truth value. We can use the predicate functions to determine whether a signal satisfies an STL formula (Boolean semantics) and also to determine \textit{how close} the signal is to satisfying or violating an STL formula (quantitative semantics). The quantitative semantics can be seen as a robustness measure or score. Conceptually, one can describe two type of robustness: \textit{spatial robustness}~\cite{fainekos_robustness_2009}, associated with the predicate functions, and \textit{timed robustness}~\cite{hutchison_robust_2010}, associated with the timing of the signals.

In this paper, we define a novel robustness score for STL that supports user-defined tradeoffs between space and time robustness at the predicate level.  
Our definition introduces two parameters: one trading off space and time robustness, and the another specifying the importance of each predicate relative to the others. %

Given our new robustness score, we would like a control synthesis algorithm that attempts to create controls such that the resulting robot trajectories maximize the new robustness. Because we are interested in robot behaviors that are responsive to environmental events, we provide a synthesis algorithm for Event-based STL (EvSTL)~\cite{gundana_event-based_2022}, a logic that extends STL by incorporating Boolean propositions, representing environmental events, in addition to the predicates. Users can therefore specify tasks that include reactions to external uncontrolled events in addition to safety and liveness requirements.  

Previous work~\cite{gundana_event-based_2022,gundana_online_2024} abstracts the EvSTL formula into a Linear Temporal Logic (LTL) formula, removing the timing information, and then transforms it into a Büchi automata used to guide the execution. In that work, when the robot can choose between different goals to achieve its task, the choice is made based on the spatial robustness of the current transition. 

To enable the robot to 
prioritizing the proposed adjustable space–time robustness,
we develop a new EvSTL synthesis algorithm based on timed automata~\cite{alur_theory_1994}, which converts specifications into constraints for receding-horizon motion planning. The motion planner selects among disjunctive goals and alternative paths through the environment using our proposed space-time robustness. 

\textbf{Contribution:}
We present two main contributions: (1) We introduce a novel space-time robustness definition for STL specifications, which captures both spatial and temporal aspects at the predicate level, allowing the user to tune the desired behavior.  (2) We create a control synthesis algorithm for EvSTL  
specifications capable of adapting to varying robustness preferences and generating feasible, robust trajectories in real time. 

\subsection{Related work}

\noindent\textbf{STL robustness metrics:} Fainekos and Pappas~\cite{fainekos_robustness_2009} defined \textit{space robustness} as the minimum change needed in a signal to violate an STL formula.  Donz\'e and Maler~\cite{hutchison_robust_2010} introduced \textit{time robustness}, which measures how much temporal shift a signal can tolerate before violating the specification;   
{
they refer to time robustness evaluated under specific predicate thresholds as \textit{space-time robustness}. Although this formulation reflects a trade-off between space and time robustness, constructing a monitor or synthesizer based on this measure may require computing a full set of robustness scores across multiple thresholds simultaneously.
}

Previous work has proposed several methods for combining the spatial and temporal aspects of satisfaction in STL.  Akazaki and Hasuo~\cite{akazaki_time_2015} proposed STL with additional averaged temporal operators, which can encourage earlier satisfaction (in Until) or longer satisfaction (in Always), though this depends on the specification design. Smoothed robustness operators are developed in~\cite{lindemann_robust_2019, uzun_optimization_2024, mehdipour_generalized_2025} to replace min/max for gradient-based synthesis; these capture some temporal behavior but are primarily intended to improve optimization performance. To our knowledge, Lin and Baras~\cite{lin_optimization-based_2020} is the only work combining space and time robustness with a hyperparameter to weigh them in motion planning. However, it does not support the Until operator, and the hyperparameter is applied uniformly across all subformulas, limiting flexibility for complex specifications.  

In Weighted STL~\cite{mehdipour_specifying_2021, cardona_mixed_2023}, users can choose to emphasize certain parts of the interval specified in the formula, which can affect robustness measures (e.g., emphasizing the first half of an eventually operator increases lag robustness). However, Weighted STL does not directly impact time robustness more generally—for example, it cannot capture (left) time robustness where if a robot arrives at its charging station earlier than the beginning of the required interval, it gains extra buffer time for possible delays. 

Weighted STL also allows prioritizing subtasks within conjunctions or disjunctions. Similarly, our proposed robustness score supports assigning importance to individual subtasks, paralleling Weighted STL. In our formulation, a predicate is emphasized in conjunctions and ignored in disjunctions, unlike in wSTL, where it is always prioritized. 

Each definition of STL robustness interprets specification satisfaction differently, due to its distinct design goals, leading to different robustness scores of signals that satisfy or violate a specification in different ways. In Sec.~\ref{sec:st_robust}, we compare our proposed robustness score with existing definitions, based on how they rank a set of signals.\\

\noindent\textbf{Reactive synthesis from STL and EvSTL specifications:} {In robotics, many tasks require the robot to react to its environment. Automata-based synthesis is well suited for such event-driven settings, but it is not designed to account for STL robustness over robot trajectories. For example, prior works~\cite{chatterjee_quantitative_2010, filiot_weighted_2020} introduce robustness measures within a weighted automata framework; however, their scores, computed from transition weights in the specification automata, differ from the quantitative semantics in~\cite{fainekos_robustness_2009,hutchison_robust_2010}.  As examples of automata-based synthesis, Balakrishnan et al.~\cite{balakrishnan_motion_2024} and Lindemann et al.~\cite{lindemann_reactive_2022} convert specifications into transition systems to guide synthesis. Our work complements these approaches by enabling optimization of planned continuous trajectories using STL space or space–time robustness over a finite horizon.} 

Optimization-based methods handle robustness effectively but struggle to track symbolic task progression, such as which parts of a specification have been completed or whether environmental events activate additional tasks.  This is, however, essential to EvSTL control synthesis due to the need of tracking environment controlled events.  
\edit{Kurtz and Lin~\cite{kurtz_mixed-integer_2022}, Raman et al.~\cite{raman_model_2014}, and Pant et al.~\cite{pant_smooth_2017}} apply mixed-integer or gradient-based solvers for control synthesis, but they do not address how to incorporate uncontrollable events that introduce new goals or how to manage partially completed tasks.  
Closed-loop control under STL~\cite{Sadraddini_robust_2015, yu_model_2023, ilyes_ro-to-go_2025} has been proposed to improve scalability and performance in uncertain environments. 
Ilyes et al.~\cite{ilyes_receding_2025} further leverage the \textit{robust satisfaction interval} (RoSI)~\cite{deshmukh_robust_2017} to enable planning with horizons shorter than the \textit{specification horizon} (“the number of steps which we need to consider in the future in order to evaluate the formula $\spec$ at the current time $\td$,” from~\cite{dokhanchi_online_2014}\edit{, Sec.~4.1}) and use \textit{syntactic separation} to track specification progress during trajectory replanning.  
Other STL/MITL synthesis approaches include time-varying CBFs~\cite{charitidou_receding_2023} and sampling-based planners~\cite{linard_real-time_2023, vasile_sampling-based_2017, barbosa_integrated_2019, marchesini_sampling-based_2025, lan_real-time_2025, sewlia_cooperative_2023}. While promising, these methods do not directly address synthesis under uncontrollable event inputs or the space-time robustness measure proposed in this work.


\section{Preliminaries}
\label{sec:prelim}
\subsection{System definitions}
We define the continuous state space $\cnfgSpc = \cntrCnfg \times \uncntrCnfg\subseteq \mathbb{R}^n$ as composed of controllable states (robot states) and uncontrollable states (environment, for example dynamic obstacles). At time step $\td$, the controllable states are denoted as $\cntrCnfgAt{\td} \in \cntrCnfg$ and the uncontrollable states as $\uncntrCnfgAt{\td} \in \uncntrCnfg$. A signal is an infinite sequence of states $\apath = \cnfgAt{0}\cnfgAt{1}\dots$ representing the behavior of the robot and the environment. We assume the controllable states evolve according to the robot’s dynamics: $\cntrCnfgAt{\td+1} = \dynamic(\cntrCnfgAt{\td}, \cntrAt{\td})$. 

{In the following, we use $\td$ to denote a discrete time step and $\tc$ to denote a specific moment in continuous time; they are related through the sampling time. 
For example, given a sampling period $\stRobSampPer=0.5$, $x_k$ when $k=3$ is equal to $x_t$ when $t=1.5$.  Although the system dynamics and our main contributions are presented in discrete form, we first introduce STL in continuous time to better explain the discretization of our proposed robustness semantics.  }

\subsection{Signal Temporal Logic}
\label{sec:stl_def}
Signal Temporal Logic~\cite{hutchison_monitoring_2004} is defined over predicates $\pred$, as shown in Eq.~\ref{eq:STL_syntax}. 
\begin{equation}
\begin{aligned}
\specSTL=\top | \pred| \neg\specSTL | \specSTL_1\wedge\specSTL_2 | \specSTL_1 U_{[a,b]} \specSTL_2
\label{eq:STL_syntax}   
\end{aligned}
\end{equation}
Each predicate $\pred$ is associates with a corresponding predicate function $\predFn(\cnfg)$. 
Semantics are shown in 
Eq.~\ref{eq:STL_semantic}. Specifically, $\apath$ satisfies $\mu$ at time $\tc$ 
if the predicate function evaluates to a non-negative 
value at that time. 
A signal $\apath$ satisfies $\specSTL_1 U_{[a,b]} \specSTL_2$ at time $\tc$ if $\apath$ satisfies $\specSTL_1$ continuously until $\specSTL_2$ is satisfied at some time $t'$ between $\tc+a$ and $\tc+b$. Additional operators are: disjunction $\specSTL_1 \vee \specSTL_2 \equiv \neg(\neg\specSTL_1 \wedge \neg\specSTL_2)${, implication $\specSTL_1 \implies \specSTL_2 \equiv (\neg\specSTL_1) \vee \specSTL_2$}, Eventually $F_{[a,b]}\specSTL \equiv \top U_{[a,b]} \specSTL$, and Always $G_{[a,b]}\specSTL \equiv \neg(\top U_{[a,b]} \neg\specSTL)$.
\begin{equation}
\begin{aligned}
\apath, \tc &\models\top \\
\apath, \tc &\models\pred\iff\predFn(\cnfgAt{\tc})\geq 0 \\
\apath, \tc &\models\neg\specSTL\iff\apath, \tc \not\models\specSTL \\
\apath, \tc &\models\specSTL_1\wedge\specSTL_2\iff\apath, \tc \models\specSTL_1\text{ and }\apath, \tc \models\specSTL_2 \\
\apath, \tc &\models\specSTL_1 U_{[a,b]} \specSTL_2\iff \exists \tc' \in [\tc+a,\tc+b]  \st \apath,\tc'\models\specSTL_2 \\
&\text{ and } \forall  \tc \leq \tc''<\tc', \apath,\tc''\models\specSTL_1  
\label{eq:STL_semantic}   
\end{aligned}
\end{equation}

\subsection{Robustness metric for STL}
\label{sec:Prelim_robust}
Given a specification $\specSTL$, a signal $\apath$, and time $\tc$, we can compute the space~\cite{fainekos_robustness_2009} or time~\cite{hutchison_robust_2010} robustness of $\apath$ with respect to $\specSTL$, denoted as $\stRob{\specSTL}{\apath}{\tc}$. Space robustness measures how much a signal that satisfies $\specSTL$ can be perturbed in value before $\specSTL$ becomes False, and vice versa, how much a signal that violates $\specSTL$ can be perturbed in value before $\specSTL$ becomes True. Time robustness measures the time shift (delay or advance) a signal can undergo before $\specSTL$ becomes False/True.  For example, when multiple routes lead to the same destination, prioritizing space robustness nudges the robot toward a wider path (to increase its distance from the wall), while prioritizing time robustness will make the robot choose a closer but possibly narrower path, since the travel time will be shorter and the robot will be more robust to delays. 

For a single predicate $\pred$, we define the space robustness semantics $\spcRob{\pred}{\apath}{\tc}$ (Eq.~\ref{eq:spc_sem}) as the predicate function value
\begin{equation}
\begin{aligned}
\spcRob{\pred}{\apath}{\tc} = \predFn(\cnfgAt{\tc})
\label{eq:spc_sem}
\end{aligned}
\end{equation}
and the left/right time robustness semantics 
$\theta^{-}({\pred},{\apath},{\tc})$, $\theta^{+}({\pred},{\apath},{\tc})$ 
(Eq.~\ref{eq:tim_sem}) as the amount of delay/advance 
$\stRobHor$ a signal can tolerate before a predicate’s truth value changes.  When calculating the robustness, $\stRobHor$ is multiplied by the indicator function $\indc{\pred}{\apath}{\tc}$ to ensure that the sign of the time robustness matches that of the predicate function.
\begin{equation}
\begin{aligned}
&\indc{\pred}{\apath}{\tc}=
\begin{cases}
    1 , \cnfgAt{\tc}\models\pred \\
    -1 , \text{otherwise}
\end{cases} \\
&\timLagRob{\pred}{\apath}{\tc}=\indc{\pred}{\apath}{\tc}*max\{\stRobHor\geq0\st \\
&\qquad\forall  \dummytc\in[\tc-\stRobHor,\tc],\indc{\pred}{\apath}{\tc}=\indc{\pred}{\apath}{\dummytc}\} \\
&\timLeadRob{\pred}{\apath}{\tc}=\indc{\pred}{\apath}{\tc}*max\{\stRobHor\geq0\st \\
&\qquad\forall  \dummytc\in[\tc,\tc+\stRobHor],\indc{\pred}{\apath}{\tc}=\indc{\pred}{\apath}{\dummytc}\} \\
\label{eq:tim_sem}
\end{aligned}
\end{equation}
Specifically, the expression $max\{\stRobHor\geq0\st\forall \dummytc\in[\tc-\stRobHor,\tc],\indc{\pred}{\apath}{\tc}=\indc{\pred}{\apath}{\dummytc}\}$ in $\theta^{-}({\pred},{\apath},{\tc})$ computes the largest interval $[\tc-\stRobHor,\tc]$ preceding the current time $\tc$ over which the predicate’s truth value remains unchanged.  The definition of $\theta^{+}({\pred},{\apath},{\tc})$ is analogous for the interval after $\tc$.

Given the robustness of a predicate (whether space or time) the robustness of an STL formula is defined recursively as  
\begin{equation}
\begin{aligned}
\stRob{\neg\varphi}{\apath}{\tc}&=-\stRob{\varphi}{\apath}{\tc}\\
\stRob{\varphi_1\vee\varphi_2}{\apath}{\tc}&=max(\stRob{\varphi_1}{\apath}{\tc},\stRob{\varphi_2}{\apath}{\tc})\\
\stRob{\varphi_1\wedge\varphi_2}{\apath}{\tc}&=min(\stRob{\varphi_1}{\apath}{\tc},\stRob{\varphi_2}{\apath}{\tc})\\
\stRob{G_{[a,b]}\varphi}{\apath}{\tc}&=min_{\tc'\in [\tc+a,\tc+b]}(\stRob{\varphi}{\apath}{\tc'})\\
\stRob{F_{[a,b]}\varphi}{\apath}{\tc}&=max_{\tc'\in [\tc+a,\tc+b]}(\stRob{\varphi}{\apath}{\tc'})\\
\stRob{\varphi_1 U_{[a,b]}\varphi_2}{\apath}{\tc}&=\\\max_{\tc'\in [\tc+a,\tc+b]}(\min(&\min_{\tc''\in [\tc,\tc')}(\stRob{\varphi_1}{\apath}{\tc''}), \stRob{\varphi_2}{\apath}{\tc'}))
\label{eq:robustness}   
\end{aligned}
\end{equation}
Intuitively, negation flips the sign of the robustness, disjunction is a max operation, conjunction a min operation, Always is a min operator over time, Eventually is a max operator over time, and Until is the maximal minimum value of the robustness of $\varphi_1$ and $\varphi_2$.  For a single predicate, time robustness gives the exact amount by which the signal can be shifted forward or backward. For more complex formulas, due to the min and max operations, the resulting time robustness is sound (the signal can be shifted by $\stRobHor$ without changing the truth value of the formula) but it may be conservative; the signal may be advanced or delayed by more than this value without changing the truth value of the formula.

\subsection{Event-based STL}

We use Event-based STL (EvSTL)~\cite{gundana_event-based_2022} to specify robot tasks where the robot must react to uncontrollable environmental events and complete corresponding subtasks within a given time bound. EvSTL is defined over predicates $\pred$, representing system states $\cnfg=(\cntrCnfgAt{\tc},\uncntrCnfgAt{\tc})$ with predicate functions $\predFn(\cnfg)$, and Boolean propositions $\event$, that represent uncontrollable environment events. An EvSTL specification $\spec$ follows the syntax in Eq.~\ref{eq:EvSTL}. The complete semantics are provided in~\cite{gundana_event-based_2022}.
\begin{equation}
\begin{aligned}
\events =& \event | \neg\events | \events_1 \wedge \events_2 \\
\preds =& \pred | \neg\pred | \preds_1 \wedge \preds_2 | \preds_1 \vee \preds_2 \\
\spec =& G(\events\implies\spec) | G_{[a,b]}\preds | F_{[a,b]}\preds | \\ &\preds_1 U_{[a,b]} \preds_2 | \spec_1 \wedge \spec_2 | \spec_1 \vee \spec_2
\label{eq:EvSTL}   
\end{aligned}
\end{equation}
The temporal formula $G(\events\implies\spec)$ specifies how events trigger tasks $\Psi$, which may be any boolean formula over non-nested temporal subformulas with intervals, or further event-triggered requirements. For example, if we require a robot to go to the exit within 30 seconds whenever there is an alarm, we would have a proposition $\event_{alarm}$ that is true whenever an alarm occurs, and the specification would be $G(\event_{alarm}\implies F_{[0,30]}\pred_{exit})$, where the predicate function $h_{\pred_{exit}}$ is positive when  the robot is at the exit.  Note that EvSTL allows any Boolean formula over the Boolean propositions; however for predicates formulas $\pred$, it only allows negation on predicates (negation normal form). {Furthermore, in this work, we consider the fragment of EvSTL in which the intervals of the Until $U$ and Eventually $F$ operators are bounded, while no restriction is imposed on the interval of the Always $G$ operator.}


\subsection{Büchi timed automata}
\label{sec:BTA}



In the following, we use Büchi timed automaton (BTA)~\cite{kanade_timed_2004} to synthesize control for EvSTL. Intuitively, a timed automaton is an automaton that tracks continuous signals, known as \textit{clocks}, that represent time. A BTA, in addition, has accepting states and Büchi acceptance condition as defined below. 
Here, we consider a simplified BTA with a local clock
$\kact$ and a global clock $\tc$ representing the physical time progression. Intuitively, $\kact$ marks the time from which we begin evaluating whether a word is accepted by the BTA.  
A BTA is defined as the tuple
$$BTA=(\stats,\sinit,\ap,\accpt,\reset,\guard,\trans)$$
where $\stats$ is the set of states, $\sinit$ is the initial state, $\ap$ is the set of atomic propositions, and $\accpt\subseteq\stats$ is the set of accepting states. $\reset=\{\emptyset,\kact:=\tc\}$
specifies whether $\kact$ is reset to the current time $\tc$. $\guard$ is a set of constraints over $\tc, \kact$ of the form $\tc\bowtie\kact+c,\ \bowtie\in\{\leq,<,\geq,>\}$ for a constant $c$. $\trans\subseteq \stats\times 2^{\ap}\times 2^{\guard}\times\reset\times\stats$ is the transition relation.

Given an infinite timed word $(\tc_0,\sigma_0)(\tc_1,\sigma_1)(\tc_2,\sigma_2)\dots$, where $\tc_i$ is the $i$-th timestamp and $\sigma_i\in 2^{\ap}$ is the set of propositions that are True at time $\tc_i$, a run of $BTA$ starts at $\sinit$. At each step, in state $\state$, we check for a transition $(\state,\sigma_i,g\in2^\guard,r\in\reset,\state')$ such that $\tc_i$ satisfies $g$. If $r=\kact:=\tc$, we reset $\kact$ to $\tc_i$. If a valid transition exists, we move to $\state'$. An infinite word is accepted if the run visits accepting states ($s\in \accpt$) infinitely often. BTAs can be used to determine whether an infinite word satisfies an MITL formula~\cite{brihaye_mightyl_2017}; loosely speaking, if one abstracts the predicates in an STL formula into Boolean propositions, it becomes an MITL formula. Given an MITL formula, one can generate a BTA that accepts words iff the words satisfy the formula. In the following we will abstract EvSTL formulas into MITL formulas and use the resulting BTAs to synthesize control. 

\begin{figure}[!htp]
  \centering
  \includegraphics[width=1.0\linewidth]{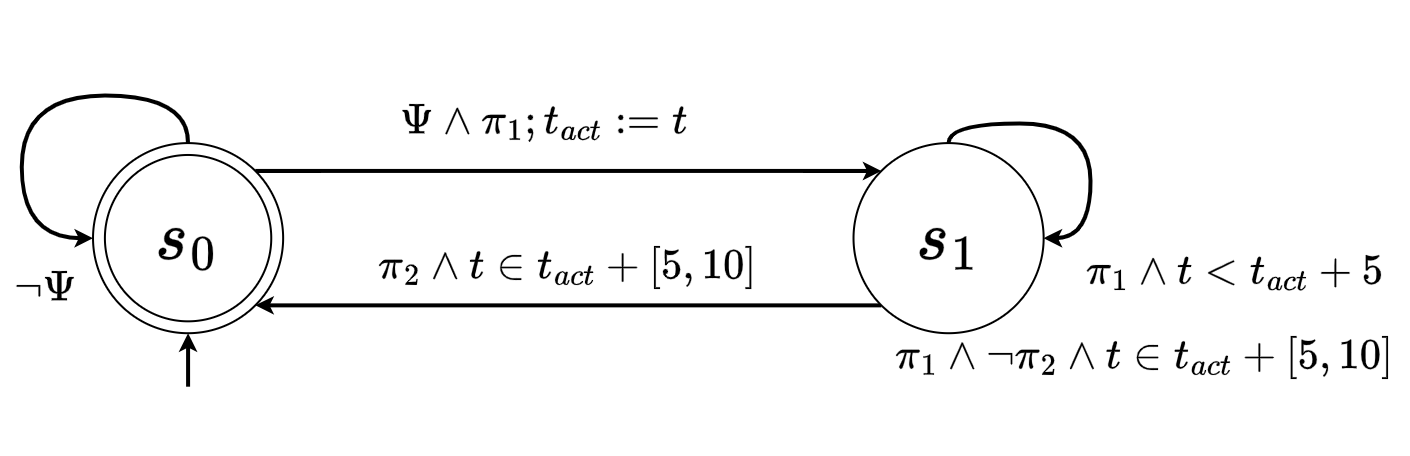}
  \caption{A Büchi timed automata corresponding to $\mu_1 U_{[5,10]} \mu_2$. 
  }
  \label{fig:BTA}
\end{figure}

To illustrate, Fig.~\ref{fig:BTA} depicts a BTA corresponding to $\Psi=\pi_1 U_{[5,10]} \pi_2$. This BTA accepts words that satisfy $\Psi$ starting at a time $t_{\Psi}$. 
Consider the word $\apath = (0,{\pi_1}),(3,{\pi_1}),(6,{\pi_2}),\dots$ and $t_{\Psi}=0$. To determine whether $\apath,0\models\Psi$, starting at $\state_0$, we follow $(\state_0,\{\pi_1,\Psi\},\emptyset,\kact:=\tc,\state_1)$, moving to $\state_1$ and resetting $\kact=t_{\Psi}=0$. On $(3,{\pi_1})$, we stay at $\state_1$ via $(\state_1,{\pi_1},\tc<5,\emptyset,\state_1)$. On $(6,{\pi_2})$, we transition back to $\state_0$ via $(\state_1,{\pi_2},\{\tc\geq5,\tc\leq10\},\emptyset,\state_0)$. Since $\state_0$ is an accepting state and visited infinitely often, the word satisfies the specification. 
\edit{
When satisfaction of $\spec$ is not required, the $\neg\spec$ transition in $\state_0$ is available. To clarify, this means only that satisfying $\spec$ is not required at that moment; it does not mean that $\spec$ must remain unsatisfied. We refer readers to~\cite{brihaye_mightyl_2017}, \textbf{Hintikka Sequences and Triggers} section, for further details.
}
Note that this simplified BTA handles only a subset of STL formulas; a more general construction is introduced in Sec.~\ref{sec:cBTA}.

\subsection{Translating STL into Büchi timed automata}
\label{sec:cBTA}


Translating an STL formula into a timed automaton makes it easier to track progress. By examining the current state and its transitions, we can tell whether the specification has already been violated, whether tasks are still pending, and what timing constraints must be met.

For an STL specification with predicates $\pred$ abstracted into propositions $\propo$ (with atomic propositions $\ap$), \cite{brihaye_mightyl_2017} proposed converting it into a set of timed automata called component Büchi timed automata (BTA){, each with its own local clock $\kact$}. Together, these components accept exactly the same timed words as the specification. The composition follows the syntax tree of the abstracted STL formula $\spec$, with each component BTA corresponding to a temporal subformula $\spec_i$. Boolean operators in the tree correspond to Boolean relations between child components. Each component is also assigned an auxiliary symbol $\ppAux\in\apaux$, which becomes true when that component accepts an infinite word. A component is activated at $\kact$, the moment we begin checking whether the subformula must hold.

A run over an infinite timed word $\word=(\tc_0,\sigma_0),(\tc_1,\sigma_1),\dots$ starts with the BTAs at the root of the syntax tree. At time $\tc_i$, in state $\state$, we check if a transition $(\state,\sigma_i,g\in 2^{\guard},r\in\reset,\state')$ exists and whether $g$ holds at $\tc_i$. If not, we may need to activate additional subformulae $\auxSub\subseteq\apaux$ to enable a valid transition $(\state,\sigma_i\cup\auxSub,g,r,\state')$. In general, multiple such subsets exist, leading to choices that can be represented as a boolean formula over $\apaux$.

A subformula can be activated multiple times, each tracked separately. Each component BTA has at most two states $\state_0,\state_1$, with $\state_0$ as both the initial and accepting state. Staying in $\state_0$ without activation satisfies the component. An activation usually moves the run to $\state_1$, which must later return to $\state_0$. To capture this, \cite{brihaye_mightyl_2017} introduced \textit{obligations} $\ob_j$, 
representing a component BTA (and subformula $\spec_i$) activated at time $\kactOf{j}$ and currently in $\state_1$, waiting for resolution.  We define $\ob_j=(\spec_i, \kactOf{j})$ as the obligation generated by formula $\spec_i$ at time $t=\kactOf{j}$.  A component may thus spawn multiple obligations over time, and resolving $\ob_j$ means $\word,\kactOf{j}\models\spec_i$.

We track obligations dynamically using the set $\obli$ and a Boolean function $\obliBool$. At each new input $(\tc_i,\sigma_i)$, we update $\obliBool$ to represent possible ways of satisfying $\spec$, and add any new obligations to $\obli$. If an obligation cannot be resolved, it becomes $\bot$ in $\obliBool$. If $\obliBool$ itself reduces to $\bot$, the specification is immediately violated. 

\begin{figure}[!htp]
  \centering
  \includegraphics[width=1.0\linewidth]{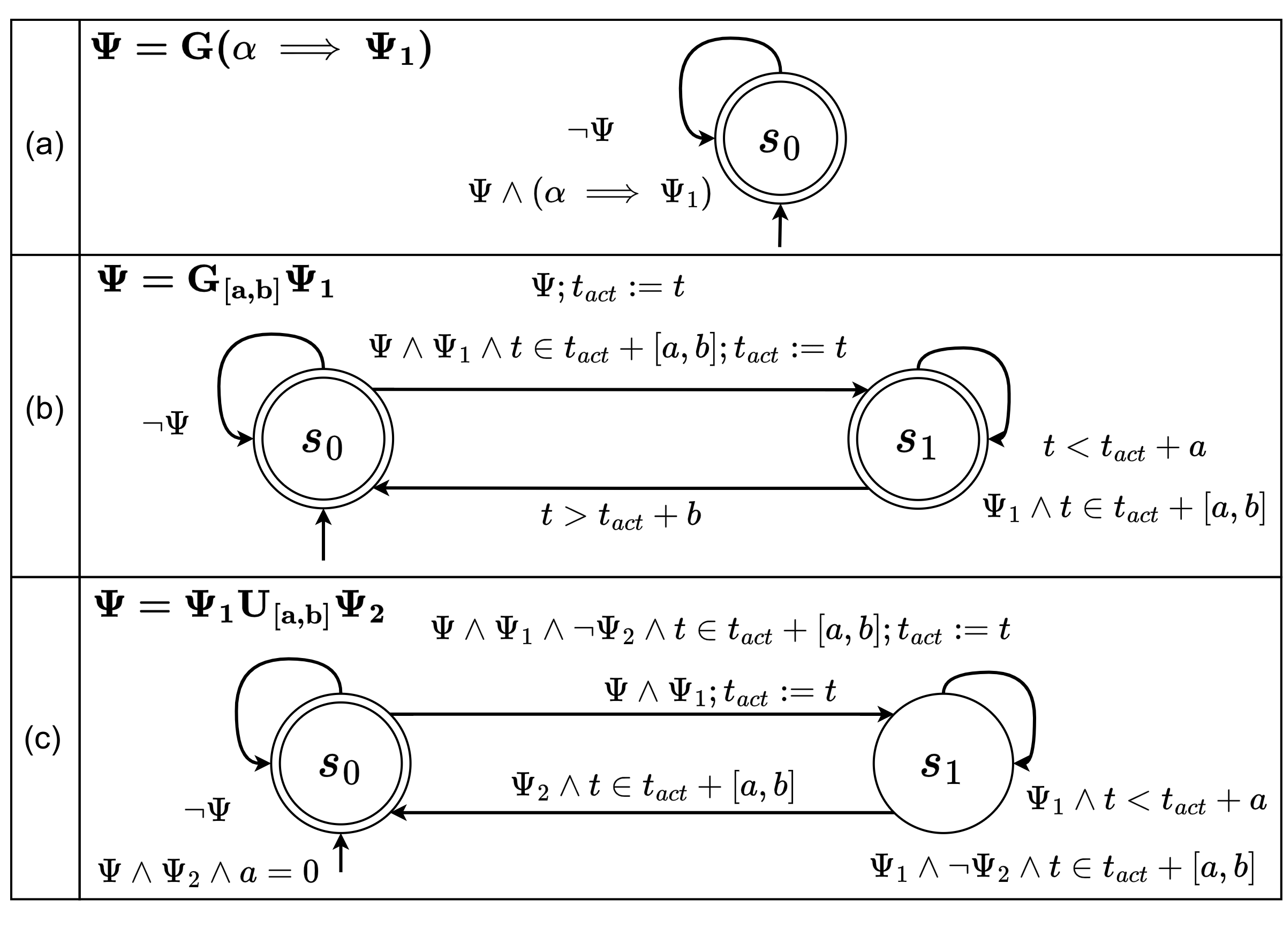}
  \caption{Three types of BTAs we can construct from any EvSTL formula $\spec$. (a) For event-triggered subformula $\spec=G(\events\implies\spec_1)$, (b) for Always subformula $\spec=G_{[a, b]}\spec_1$, (c) for Until subformula $\spec=\spec_1 U_{[a,b]} \spec_2$.  The BTA for $F_{[a,b]}\spec_1$ is equivelant to $\top U_{[a,b]} \spec_1$.  
  }
  \label{fig:BTAs}
\end{figure}

For EvSTL specifications, all components fall into the types shown in Fig.~\ref{fig:BTAs}, corresponding to temporal subformulas in Eq.~\ref{eq:EvSTL}. Components of type Fig.~\ref{fig:BTAs}-(a) do not generate obligations \edit{although they still carry an activation time}; they remain in $\state_0$ and simply ensure that incoming events $\events$ activate subformulae in $\spec_1$. Obligations always arise from components of type Fig.~\ref{fig:BTAs}-(b),(c), which only contain predicates. Thus, for EvSTL, obligations always reduce to boolean combinations of non-nested temporal formulas.
{Note that, although component BTAs do not have sink nodes, a run will fail if no valid transition can be found}. We provide a detailed example in Sec.~\ref{sec:Synthesis}. 

\section{Space-Time Robustness}
\label{sec:st_robust}
In this work, we propose a new notion of space-time robustness. As described in Sec.~\ref{sec:Prelim_robust}, the (left) time robustness of a predicate measures the maximum delay a signal can incur before it violates the specification, which is determined by how long the signal has satisfied the predicate ($\stRobHor$ in Eq.~\ref{eq:tim_sem}). For example, if a robot reaches the goal after 5 seconds and remains there, with a predicate function returning positive values whenever the robot is at the goal, the left time robustness at $\tc=20$ is 15: delaying the robot by 15 seconds would still make the predicate  True at $\tc=20$. Roughly speaking, one can view the left time robustness of a predicate as an integral over time from when the predicate becomes True, until it is required to be True. 
Building on this idea, we compute space-time robustness by integrating the space robustness value of the predicate, instead of time, over this interval; the longer the satisfaction duration or the higher the space robustness, the larger the overall robustness.

The above definition combines aspects of both space and time. However, if the user wants space-time robustness to emphasize space robustness at specific points in the interval, a window function can be applied to the integration, as shown in Eq.~\ref{eq:st_rob_pred}. Formally, for predicates we define $\stRobSupScript{\pred}{\apath}{\tc}{-}$ as the \textit{left space-time robustness}: 
\begin{equation}
\begin{aligned}
&\stRobSupScript{\pred}{\apath}{\tc}{-}=\int_{\tc-\stRobHor}^{\tc}\epsilon(\tc-\dummytc)\predFn({\cnfgAt{\dummytc}})d\dummytc\\
&\stRobHor=\max\{\stRobHor | \stRobHor\geq0, \forall\dummytc\in[\tc-\stRobHor,\tc],\\
&\qquad\qquad\indc{\pred}{\apath}{\tc}=\indc{\pred}{\apath}{\dummytc}\}
\label{eq:st_rob_pred}   
\end{aligned}
\end{equation}
Here, $\stRobHor$ denotes the interval since the signal changed the truth value of the predicate,
and $\epsilon(\tc)$ is the window function. The space-time robustness of an arbitrary STL formula is computed using the recursive rules in Eq.~\ref{eq:robustness}.  We can define the right space-time robustness in a similar manner but omit it for brevity.\\

\begin{proposition}
\label{pf:st_proof}
\edit{Given $\epsilon(t)=\delta(t)$, or $\forall \tc, \epsilon(\tc)>0$, $\varrho^{-}(\pred,\apath,\tc)\geq 0$ if and only if $h(\cnfgAt{\tc})\geq0$.} 
\end{proposition}

\begin{proof}
\edit{
When $\epsilon(t)=\delta(t)$, $\varrho^{-}(\pred,\apath,\tc)=\int_{\tc-\stRobHor}^{\tc}\delta(\tc-\dummytc)\predFn({\cnfgAt{\dummytc}})d\dummytc=\predFn({\cnfgAt{\tc}})$, so the proposition holds.
}

\edit{
For the second case (positive $\epsilon$), we define the indication function $\mathrm{sgn}(x)=1$ if $x\geq0$ and $-1$ otherwise.  From the definition of $\stRobHor$ and $\epsilon(\cdot)>0$, we know $\forall\dummytc\in[\tc-\stRobHor,\tc]$, $\mathrm{sgn}(\epsilon(\tc-\dummytc)\predFn({\cnfgAt{\dummytc}}))=\mathrm{sgn}(\predFn({\cnfgAt{\tc}}))$.
} 

\edit{
($\Rightarrow$) Suppose as contradiction that $\stRobSupScript{\pred}{\apath}{\tc}{-}\geq 0$ and $\predFn({\cnfgAt{\tc}})<0$.  Due to the definition of $\Delta$, $\forall\dummytc\in[\tc-\stRobHor,\tc],\epsilon(\tc-\dummytc)\predFn({\cnfgAt{\dummytc}})<0$, then $\stRobSupScript{\pred}{\apath}{\tc}{-}<0$, which is a contradiction.  Hence $\predFn({\cnfgAt{\tc}})\geq0$.
}

\edit{
($\Leftarrow$) $\predFn({\cnfgAt{\tc}}) \geq 0$ implies $\forall\dummytc\in[\tc-\stRobHor,\tc],\epsilon(\tc-\dummytc)\predFn({\cnfgAt{\dummytc}})\geq0$, which further implies $\stRobSupScript{\pred}{\apath}{\tc}{-}\geq0$.
}
\end{proof}

\edit{Based on Proposition~\ref{pf:st_proof}, space-time robustness is sign-consistent with the qualitative predicate semantics of Eq.~\ref{eq:STL_semantic}, in the same way that spatial and temporal robustness are sign-consistent with it by construction (Eq.~\ref{eq:spc_sem}, Eq.~\ref{eq:tim_sem}). Since space-time robustness follows the same recursive construction as Eq.~\ref{eq:robustness} for Boolean and temporal operators, and since min, max, and negation preserve sign-consistency of their operands by structural induction, the equivalence of satisfaction properties established at the predicate level extend directly to arbitrary STL formulas. }

\noindent \textbf{Choice of $\epsilon(\tc)$:} If we use a Dirac delta function as the window function $\epsilon(\tc)=\direc(\tc)$ for space-time robustness, we only consider the predicate’s value at the current time, reducing it to space robustness~\cite{fainekos_robustness_2009}. Alternatively, with $\epsilon(\tc)=1$ and a trivial predicate function that returns $1$ when satisfied and $-1$ otherwise, the integration yields $\pm\stRobHor$, reducing the space-time robustness to timed robustness, as in~\cite{hutchison_robust_2010}.


To adjust the balance between space and time robustness, we parameterize $\epsilon(\tc)$ to emphasize either the current time (yielding space robustness), the the entire interval $\stRobHor$ (yielding space-time robustness), or any combination thereof. Additionally, we scale $\epsilon(\tc)$ so that we can define relative predicate importance, as discussed next. 

\edit{
We choose the window function $\epsilon(\tc)=\stscale \frac{\ln(\stconst)\stconst^\tc}{\stconst^\stRobSampPer - 1}$, where $\stconst \in (0,1)$ and $\stscale>0$. 
If we discretize the integral with sample time $\stRobSampPer$ under the zero-order hold assumption, the integral $\int_{\tc-\stRobHor}^{\tc}\stscale \frac{\ln(\stconst)\stconst^{\tc-\dummytc}}{\stconst^\stRobSampPer - 1}\predFn({\cnfgAt{\dummytc}})d\dummytc$ in Eq.~\ref{eq:st_rob_pred} becomes $\sum_{i=0}^{\stRobHor/\stRobSampPer-1}{\stscale \stconst^{i\stRobSampPer}\predFn({\cnfgAt{\tc-i\stRobSampPer}})}$.  
When $\stconst\to0$, only the first term remains nonzero, therefore the space-time robustness reduces to space robustness. Conversely, when $\stconst\to1$, all terms approach $\stscale\predFn({\cnfgAt{\tc-i\stRobSampPer}})$, and we recover the sum of predicate function values over the interval, yielding space-time robustness. $\stscale$ directly scales the robustness value. With a very small $\beta$, the robustness score in conjunctions is dominated by this predicate (due to the minimum), while in disjunctions it is effectively ignored.
}

\edit{
We formally define the discrete form of space-time robustness: $\stRobSupScript{\predST}{\apath}{\td}{-}=\sum_{i=0}^{\stRobHor/\stRobSampPer-1}{\stscale \stconst^{i\stRobSampPer}\predFn({\cnfgAt{\td-i}})}$ where $\predST$ means the space-time robustness of the predicate $\pred$ is parameterized by $\gamma,\beta$.
An additional advantage of this formulation is its computational efficiency when discrete signals arrive sequentially, such as when computing robustness in a runtime monitor or sampling a new node in a rapidly exploring random tree (RRT).  Given that $\predFn(\cnfgAt{\td-1})$ and $\predFn(\cnfgAt{\td})$ have the same sign, we can update the robustness incrementally as $\stRobSupScript{\predST}{\apath}{\td}{-}=\stscale\predFn(\cnfgAt{\td}) + \stconst^{\stRobSampPer}\stRobSupScript{\predST}{\apath}{\td-1}{-}$. 
If the sign changes, we restart the integral.  }
In the following, since $0^0$ is undefined, we set $\stconst=0.0$ to a very small value, $\stconst=10^{-300}$, so that $\stconst^i$ equals 1 when $i=0$ and is negligible when $i\neq 0$. 

\begin{figure}
    \centering
    \includegraphics[width=1.0\linewidth]{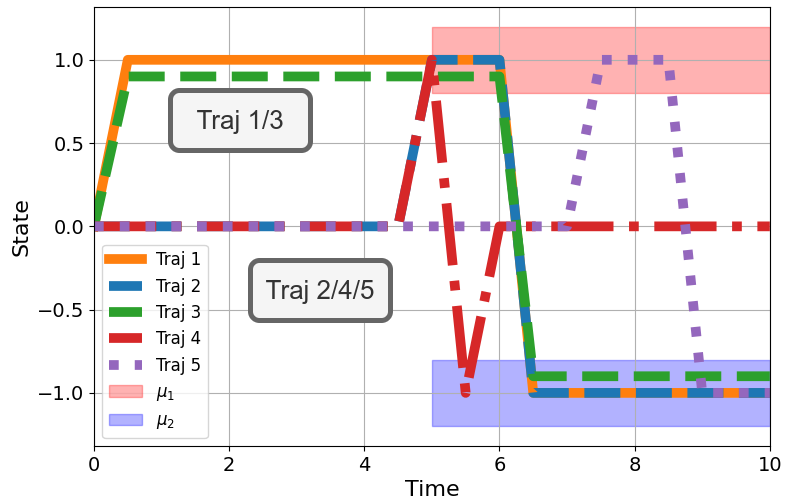}
    \caption{
    We visualize five 1-D signals $x_{\tc}$ (Traj 1 to Traj 5) that satisfy the specification $\spec=F_{[5,10]}\pred_1\wedge F_{[5,10]}\pred_2$, where $\pred_1:=|x-1|<0.2$ and $\pred_2:=|x+1|<0.2$.  Satisfying the specification requires reaching both the red region ($\pred_1$, near $x=1$, time interval [5,10]) and the blue region ($\pred_2$, near $x=-1$, time interval [5,10]). Traj 1 reaches the red region as early as possible. Traj 2 reaches it just before the interval begins and then follows the same path as Traj 1. Traj 3 visits both regions at the same times as Traj 1 but has a smaller spatial robustness. Traj 4 briefly visits each region near the beginning of the interval. Traj 5 stays in each region for the same duration as Traj 2 but visits them later within the interval.}
    \label{fig:traj_cmp}
\end{figure}

\begin{figure*}[!ht]
  \includegraphics[width=1\linewidth]{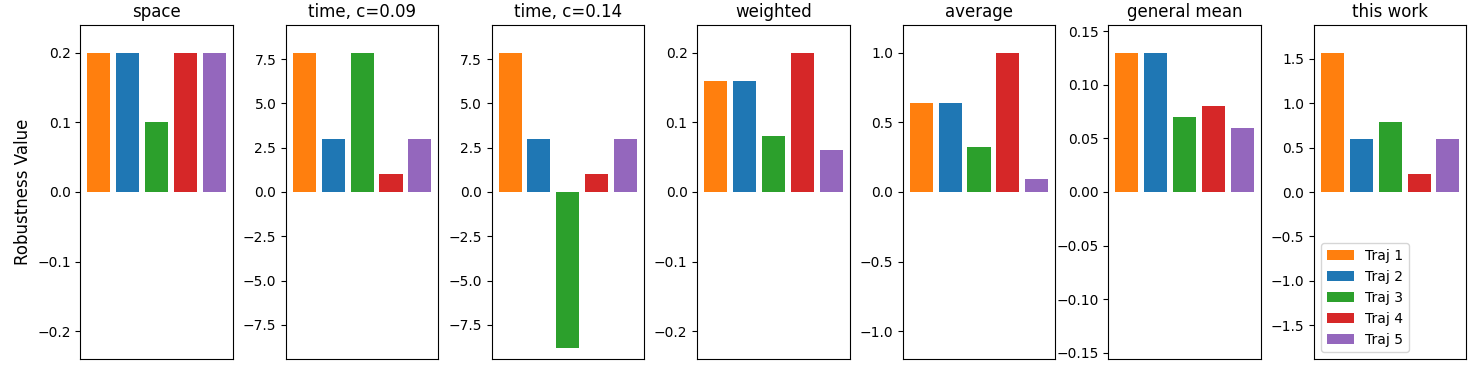}
  \caption{
    We compare how different robustness definitions rank the different satisfying trajectories (Fig.~\ref{fig:traj_cmp}) under the specification $\spec=F_{[5,10]}\pred_1\wedge F_{[5,10]}\pred_2$.  Space robustness~\cite{fainekos_robustness_2009} assigns identical scores to all trajectories except Traj 3. Time robustness $\theta_c^{-}$~\cite{hutchison_robust_2010} with $c=0.09$ favors earlier arrival at the red region, regardless of spatial differences; increasing the threshold to $c=0.14$ yields a negative score for Traj 3. Weighted robustness~\cite{mehdipour_specifying_2021}, with larger weights near the beginning of the interval, promotes early arrival and produces the same ranking as average robustness~\cite{akazaki_time_2015}, which ranks Traj 4 highest despite its brief satisfaction of both predicates. General mean robustness~\cite{uzun_optimization_2024}, using the same weights, favors trajectories that arrive earlier and remain longer in the regions but does not distinguish between Traj 1 and Traj 2.
    The proposed space-time robustness encourages earlier arrival and stronger spatial satisfaction. It ranks Traj 1 the highest, distinguishes it from Traj 2 and Traj 3, and penalizes the brief satisfaction of Traj 4. Due to the definition of times robustness, the robustness score for Traj 2 and 5 are the same.}
  \label{fig:rob_cmp}
\end{figure*}
\begin{example}
\label{exm:rob_cmp}
{To illustrate how our proposed space-time robustness differs from other robustness measures, we compute the robustness scores of a set of 1-dimensional signals with respect to the specification:}
{\[
\spec=F_{[5,10]}\pred_1\wedge F_{[5,10]}\pred_2
\]}
{where $\pred_1:=|x-1|<0.2$ and $\pred_2:=|x+1|<0.2$ and a signal must satisfy both predicates in the time interval [5,10] to satisfy $\spec$.}
\end{example}

{Fig.~\ref{fig:traj_cmp} depicts five signals (trajectories), Traj 1 to Traj 5, all satisfying the specification. Here, the sampling period is $\stRobSampPer=0.5$. 
Traj 1 satisfies $\pred_1$ (reaches the red region) as early as possible and then satisfies $\pred_2$ (reaches the blue region) at $\tc=6.5$. Traj 2 satisfies $\pred_1$ just before the interval begins ($\tc=5$) and then follows the same path as Traj 1. Traj 3 satisfies $\pred_1$ and $\pred_2$ at the same times Traj 1 does, but with smaller space robustness, reaching only $x=\pm0.9$ and thus achieving a space robustness of 0.1 instead of 0.2. Traj 4 briefly satisfies each predicate near the beginning of the interval without remaining inside for long. Traj 5 stays in each region for the same duration as Traj 2 but visits them later within the interval. Tab.~\ref{tab:traj_cmp_qual} summarizes their qualitative differences.}

\begin{table}[!ht]
    \begin{center}
    \begin{tabular}{| m{3em} || m{5em} | m{5em} | m{5em} | m{5em} |}
        \hline 
        Traj. & Early Arrival (In Interval) & Early Arrival (Before Interval) & Brief Satisfaction  & Max. Spatial Robustness \\
        \hline \hline
        1 & Yes & Yes & No  & Yes \\
        \hline 
        2 & No  & Yes & No  & Yes \\
        \hline 
        3 & Yes & Yes & No  & No  \\
        \hline
        4 & No  & Yes & Yes & Yes \\
        \hline
        5 & No  & No  & No  & Yes \\
        \hline
    \end{tabular}
    \end{center}
    \caption{Qualitative comparisons of the trajectories; all satisfy the specification} 
    \label{tab:traj_cmp_qual}
\end{table}

{We compare the proposed space-time robustness, here $\stconst=0.99,\stscale=1.0$ (we demonstrate the effect of both parameters in Sec.~\ref{sec:demo}), 
with space robustness~\cite{fainekos_robustness_2009}, time robustness with different thresholds $c$ (space-time robustness $\theta_c^{-}$ in~\cite{hutchison_robust_2010}), weighted robustness (wSTL in~\cite{mehdipour_specifying_2021}), average robustness (AvSTL in~\cite{akazaki_time_2015}), and general mean robustness (D-GMSR in~\cite{uzun_optimization_2024}) in Fig.~\ref{fig:rob_cmp}. 
Note that each robustness definition produces a different range of values for the robustness score; the purpose of this figure is to demonstrate how the different scores differentiate the different trajectories.  

As seen in Fig.~\ref{fig:rob_cmp}, Space robustness assigns the same score to all trajectories except Traj 3, since the others reach $x=\pm1$ and achieve a spatial margin of 0.2. Time robustness favors earlier arrival at the first region, even before the interval starts, giving Traj 1 a higher score. With a lower threshold $c=0.09$, it treats Traj 1 and Traj 3 identically because they enter and leave the regions at the same time despite different spatial margins. A difference between Traj 1 and 3 appears only when the threshold is higher than the spatial robustness of Traj 3; here, by setting $c=0.14$ while space robustness of Traj 3 is 0.1. In general, capturing spatial differences with time robustness requires evaluating multiple thresholds.}

{For weighted robustness, we assume a preference for earlier arrivals and assign a weight of 1 at $\tc=5$, decreasing linearly to 0 at $\tc=10$. This emphasizes satisfaction early in the interval, similar to average robustness. Both measures rank Traj 4 highest due to its earliest arrival at the blue region, followed by Traj 1, Traj 2, Traj 3 (penalized for lower spatial margin), and finally Traj 5, which arrives latest. For general mean robustness, using the same weights, Traj 4 is penalized more strongly than under weighted or average robustness. However, it does not distinguish between Traj 1 and Traj 2.}

{The proposed space-time robustness favors Traj 1 for early arrival while penalizing Traj 3 for weaker spatial satisfaction. It assigns the same score to Traj 2 and Traj 5 because they remain in each region for equal durations. Traj 4 receives the lowest score due to its very short visits.}

Intuitively, the proposed space-time robustness shares similar temporal sensitivity with time robustness while simultaneously accounting for spatial margins. It is well suited for users who prefer earlier arrival, longer duration, and stronger spatial satisfaction. This behavior arises from its focus on predicate-level time-shift properties, similar to time robustness. 

\section{EvSTL Synthesis with Space-time Robustness}
\label{sec:Synthesis}
We present an algorithm for synthesizing control from EvSTL specification while taking into account space-time robustness. EvSTL can capture tasks that include safety, reaching goals, reacting to external events and is suitable for dynamic environments. The original work that defined EvSTL~\cite{gundana_event-based_2022} tackles the synthesis problem by abstracting time away, and converting EvSTL specifications into Büchi automata. At each time step, the automaton provides allowed transitions, identifying predicates to satisfy based on environmental events. 
Furthermore, their robustness score is defined as either the time remaining to reach goals (if not yet reached) or the predicate function values (space robustness). This score depends only on the current automaton state, enabling instant decisions and responsiveness to events and dynamic objects, but it does not account for robustness of future actions beyond the current transition.

In this work, we first transform the specification into MITL and then dynamically create component BTAs which we use as constraints for the generated control. 
The benefit of using component BTAs to represent the specification instead of Büchi automata, as in~\cite{gundana_event-based_2022}, are twofold. First, 
decision-making using Büchi automata abstracts away the time intervals from the EvSTL specifications, whereas obligations $\ob_j=(\spec_i, \kactOf{j})$ retain all information, including the intervals, enabling synthesis that takes into account the timing requirements and predicate functions holistically. 
\edit{
In addition, the Boolean function over obligations $\obliBool$ directly induces constraints through the space-time robustness over future trajectories, enabling “look-ahead” planning without the need to compose a single overall timed automaton and plan within its state space, whose size can grow exponentially during composition~\cite{brihaye_mightyl_2017}.
}

\begin{example}
\label{exm:evstl_compare}
\edit{
To motivate our use of BTAs for synthesizing control, consider a robot moving in 1D, required to satisfy an EvSTL specification $\spec=G(\event\Rightarrow(F_{[5,6]}\pred_1 \wedge F_{[0,9]}\pred_2))$, with predicate functions $\predFnx{1}{\cnfg}:=0.12-|x-1|$ and $\predFnx{2}{\cnfg}:=0.12-|x-1.75|$. Once the robot receives an event $\event$, it must satisfy $\pred_1$ at some $t\in[5,6]$ and 
satisfy $\pred_2$ before $t=9$. The robot is subject to a velocity limit of 0.25 m/s. 
}
\end{example}

\begin{figure}[!ht]
  \includegraphics[width=\linewidth]{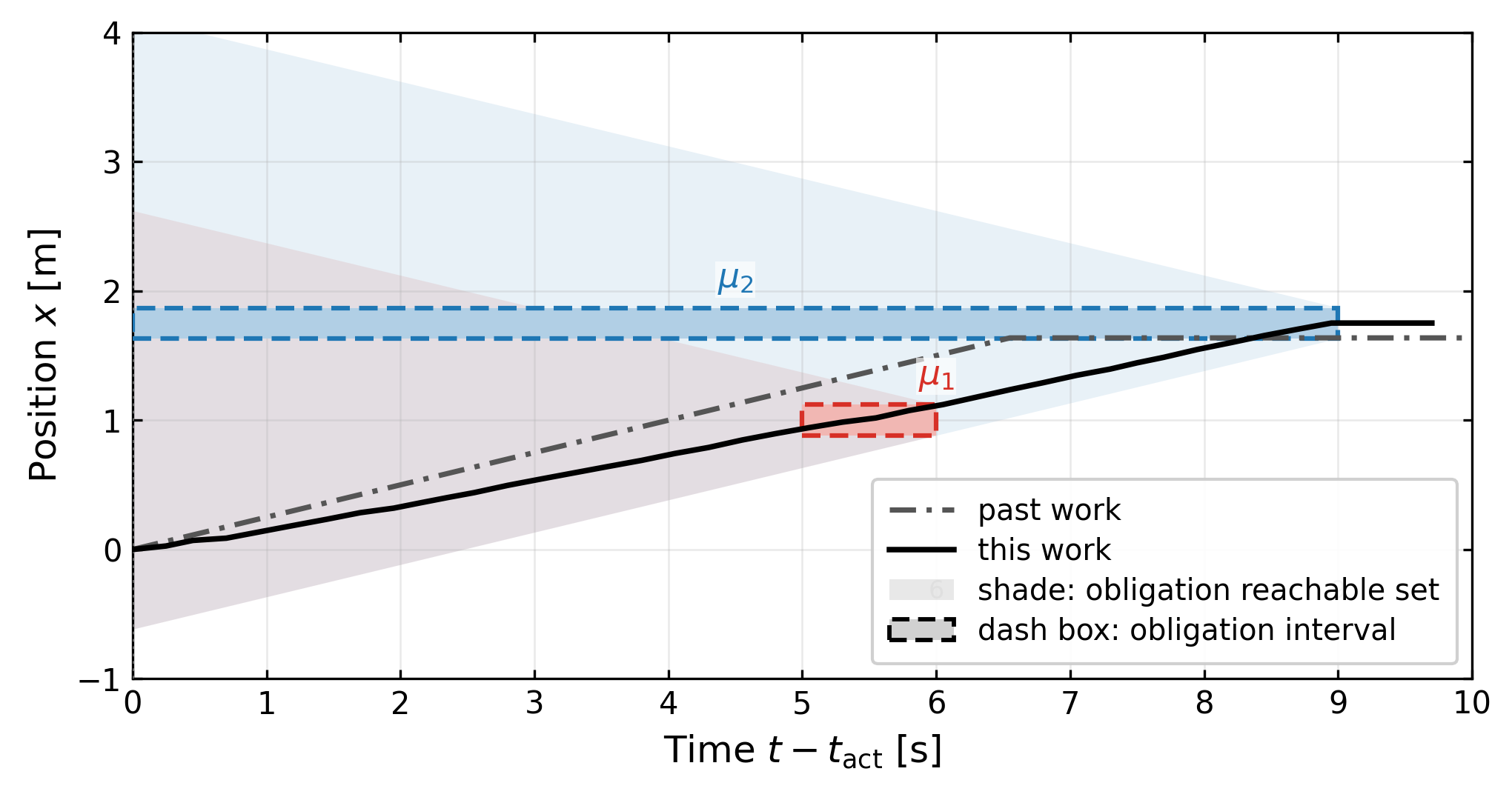}
  \caption{\edit{
  We show the trajectories synthesized by prior work~\cite{gundana_event-based_2022} and this work for the specification $\spec=G(\event\Rightarrow(F_{[5,6]}\pred_1 \wedge F_{[0,9]}\pred_2))$ once an event is triggered. The dashed boxes represent the combined time and position for satisfying the predicates. i.e. a successful trajectory must reach inside both boxes. The shaded regions denote the reachable set for the predicate; given the velocity constraint, the robot can reach the dashed box only if it remains in the shaded region. Prior work translates $\spec$ into LTL to construct a Büchi automaton, with the time interval information incorporated back into the automaton-level decision making. As a result, the robot chooses to reach $\pred_2$ first because its time interval starts at 0, causing it to fail to reach $\pred_1$ later (gray dash-dot line). In contrast, our framework converts both obligations into motion planning constraints, as described in Sec.~\ref{sec:Synthesis}. The robot therefore recognizes that reaching $\pred_2$ first leads to an infeasible trajectory and instead chooses to reach $\pred_1$ first (black solid line).
  }
  }
  \label{fig:evstl_compare}
\end{figure}

\edit{
We compare, in Fig.~\ref{fig:evstl_compare}, the robot's motion using the approach in this work and using~\cite{gundana_event-based_2022} to synthesize control. 
The trajectory planned by~\cite{gundana_event-based_2022} (gray dashed line) 
selects $\pred_2$ before $\pred_1$ due to its timing constraints. Here, $\pred_2$ is selected at $t=0$ because $\pred_1$ does not need to be satisfied until $t=5$. By the time the robot reaches $\pred_2$ at $t\sim6.5$, it is too late to satisfy $\pred_1$. 
In contrast, this work, with $\stconst=0,\stscale=1$ for both predicates, incorporates the obligations $\obliBool$ directly into the motion planning problem and identifies reaching $\pred_1$ first as the only feasible option, resulting in the black solid trajectory.
}

\subsection{Problem Formulation}

Given $\cnfgSpc = \cntrCnfg \times \uncntrCnfg$, dynamics $\cntrCnfgAt{ \td  + 1} = \dynamic{(\cntrCnfgAt {\td}, \cntrAt{\td})}$ s.t. $\cntrAt{\td}\in\setCntr\subseteq\real^{n_{\cntr}}$, {sampling period $\stRobSampPer$}, predicates $\predST\in M$, predicate functions $\predFn({\cnfg})$, 
environment events $\events\in\ap$, and an EvSTL specification $\spec$ over $M$ and $\ap$, synthesize control $\cntrAt{\td}$,  such that the resulting {discrete-time} robot trajectory $\apath$ satisfies $\spec$ ($\apath, 0 \models\Psi$) while optimizing the space-time robustness.

\subsection{Receding Horizon Control Synthesis For EvSTL}
\label{sec:rhc}

We consider specifications where the robot task is dependent on uncontrolled continuous state (e.g., dynamic obstacles), and external events (e.g., an alarm); therefore, the robot must react to these events as they happen. 
We synthesize robot control using the receding horizon control (RHC) paradigm, where the robot plans up to horizon $\horizon$, executes the first action, and replans with updated information.

As an initial step before execution, we abstract the predicates in the EvSTL specification into propositions $\predSet$, where each proposition in the set corresponds to a predicate function.
We then convert the abstracted specification into a set of component BTAs $\autoMap$ following~\cite{brihaye_mightyl_2017}, together with a set of auxiliary symbols $\apaux$ corresponding to temporal subformulae/component BTAs in $\autoMap$ (See Sec.~\ref{sec:BTA},\ref{sec:cBTA}). We also derive the initial set of obligations $\obli$ and a Boolean formula $\obliBool$ over them, capturing obligations not triggered by events (e.g., always avoiding obstacles). This information, along with the robot dynamics $\dynamic$ and planning horizon $\horizon$, is the input to the control synthesis procedure (Algo.~\ref{code:01_Synthesizer}).

At each time step $k_0$, unresolved obligations are updated in $\obli$ and $\obliBool$, and a motion planning problem is constructed to generate a finite plan $\apath_{k_0+\horizon}=\cnfgAt{0}\dots\cnfgAt{k_0+\horizon}$, where $\cnfgAt{0}\dots\cnfgAt{k_0-1}$ is the robot’s past trajectory, that satisfies $\obliBool$ (Algo.~\ref{code:01_Synthesizer}, line~\ref{line:01_abstract}–\ref{line:01_control}).
The motion planning problem is formulated in Eq.~\ref{eq:motion_planner_ps}, where $\stRobProspUB{\obliBool}{\apath}{0}$ is the approximated \edit{upper-bound} robustness of a partial trajectory through the planning horizon $\td_0+\horizon$ (described in Sec.~\ref{sec:parital}).

\begin{equation}
\begin{aligned}
&\apath_{\td_0+\horizon}=\argmax_{\apath}{\stRobProspUB{\obliBool}{\apath}{0}} \text{  s.t. }\\
&\qquad\stRobProspUB{\obliBool}{\apath}{0}\geq 0 \\
&\qquad \forall \dummytd\in[\td_0,\td_0+\horizon],\cnfgAt{\dummytd+1}= \dynamic(\cnfgAt{\dummytd}, \cntrAt{\dummytd}),\cntrAt{\dummytd}\in\setCntr
\label{eq:motion_planner_ps}
\end{aligned}
\end{equation}

\noindent\textbf{Robustness of obligations:} 
\edit{
For brevity, given $\ob_j=(\spec_i, \kactOf{j})$, we let $\stRobProspUB{\ob_j}{\apath}{\tc}=\stRobProspUB{\spec_i}{\apath}{\kactOf{j}}$. 
Accordingly, the partial trajectory robustness of $\obliBool$ is defined as
$\stRobProspUB{\ob_1\vee\ob_2}{\apath}{t}=\max(\stRobProspUB{\ob_1}{\apath}{t},\stRobProspUB{\ob_2}{\apath}{t})$ and
$\stRobProspUB{\ob_1\wedge\ob_2}{\apath}{t}=\min(\stRobProspUB{\ob_1}{\apath}{t},\stRobProspUB{\ob_2}{\apath}{t})$.
In addition, for subformulas that contain events, as shown in Fig.~\ref{fig:BTAs}-(a), we define $\stRobProspUB{\spec_i}{\apath}{\kactOf{j}}=\infty$ so that, once an event occurs, the robustness of the right-hand side of the implication governs the behavior.
}

In Algo.~\ref{code:01_Synthesizer}, $\xtosym{\cnfg}{\ap,\predSet}$ determines the truth values of propositions in $\ap$ and $\predSet$. 
$\btaUpdate{\autoMap}{\ap,\predSet}{\apaux}{\obli}{\obliBool}{\abstracts}{k_0}$ then updates $\autoMap$ with $k_0$ and symbolic information, producing updated $\obli$ and $\obliBool$. 

To solve the motion planning problem in Eq.~\ref{eq:motion_planner_ps}, we adapt the RRT-based STL motion planning method from~\cite{sewlia_cooperative_2023,linard_real-time_2023}, replacing the cost function with the proposed approximation, and enforcing dynamic constraints on the resulting plan.
We construct a rough plan $\apath_{k_0+\horizon}$ in $\rrtupd{\tree}{\obli}{\obliBool}{\cnfg}{k_0}{\dynamic}{\horizon}$ by selecting the branch in the tree with the maximum approximated robustness $\stRobProspUB{\obliBool}{\apath}{0}$, 
\edit{and use tie-breaking rules to ensure consistency.}
\edit{
If some obligations are beyond reach, with {specification horizons} extending beyond the planning horizon and not yet satisfied, we assign a \textit{focus} obligation $\activateFocus\in\obli$ that should be reached first, to mitigate the overestimation of a branch's robustness. 
Sec.~\ref{sec:focus} provides details on the focus obligation and tie-breaking rules.
Similarly, we can identify $\activateFocusedSet\subseteq\obli$ 
(obligations reached by the branch) and $\activateObliSet\subseteq\obli$ 
(obligations that need to be reached beyond the planning horizon $\td_0+\horizon$).
These three categories represent activated obligations tracked by a branch, whose satisfaction implies satisfaction of the overall EvSTL formula.
}

\edit{
$\smoother(\activateFocusedSet,\activateFocus,\activateObliSet,\apath_{k_0+\horizon},\dynamic)$ 
is used to smooth the rough RRT plan into a smooth, more space-time-robust path that satisfies the dynamic constraints, as described in Sec.~\ref{sec:smooth}.  
The smoother does not select a set of obligations to be satisfied, but rather is given the set by the RRT. 
The smoothed plan is then added back to $\tree$ as a new branch, and $\follow{\apath_{k_0+\horizon}}$ generates the robot's control inputs from the smoothed path.
} 

\begin{algorithm}
    \SetKwInOut{Input}{Input}
    \SetKwInOut{Output}{Output}
    \SetAlgoLined\DontPrintSemicolon
        
    \Input{$\ap, \predSet, \autoMap, \apaux, \obli, \obliBool, \dynamic, \horizon$}
    \Output{$\cntr$}

    $\tree\gets\{\}$\;
    
    \While{$\ctrue$}{
        \tcc{get sensor data $\cnfg$ at current time step $k_0$}
        $\abstracts\gets\xtosym{\cnfg}{\ap,\predSet}$\; \label{line:01_abstract}
        $\obli, \obliBool\gets\btaUpdate{\autoMap}{\ap,\predSet}{\apaux}{\obli}{\obliBool}{\abstracts}{k_0}$\;\label{line:01_btaudp}
        \edit{
        $\apath_{k_0+\horizon},\tree,\activateFocusedSet,\activateFocus,\activateObliSet\gets\rrtupd{\tree}{\obli}{\obliBool}{\cnfg}{k_0}{\dynamic}{\horizon}$\;\label{line:01_rrt}
        }
        \edit{
        $\apath_{k_0+\horizon}\gets\smoother(\activateFocusedSet,\activateFocus,\activateObliSet,\apath_{k_0+\horizon},\dynamic)$\;\label{line:01_smooth}
        }
        $\tree\gets\rrtadd{\tree}{\apath_{k_0+\horizon}}$\;\label{line:01_add}
        $\cntr\gets\follow{\apath_{k_0+\horizon}}$\;\label{line:01_control}
    }

\caption{$\syntheName$}
\label{code:01_Synthesizer}
\end{algorithm}

\begin{figure*}[!ht]
  \includegraphics[width=1\linewidth]{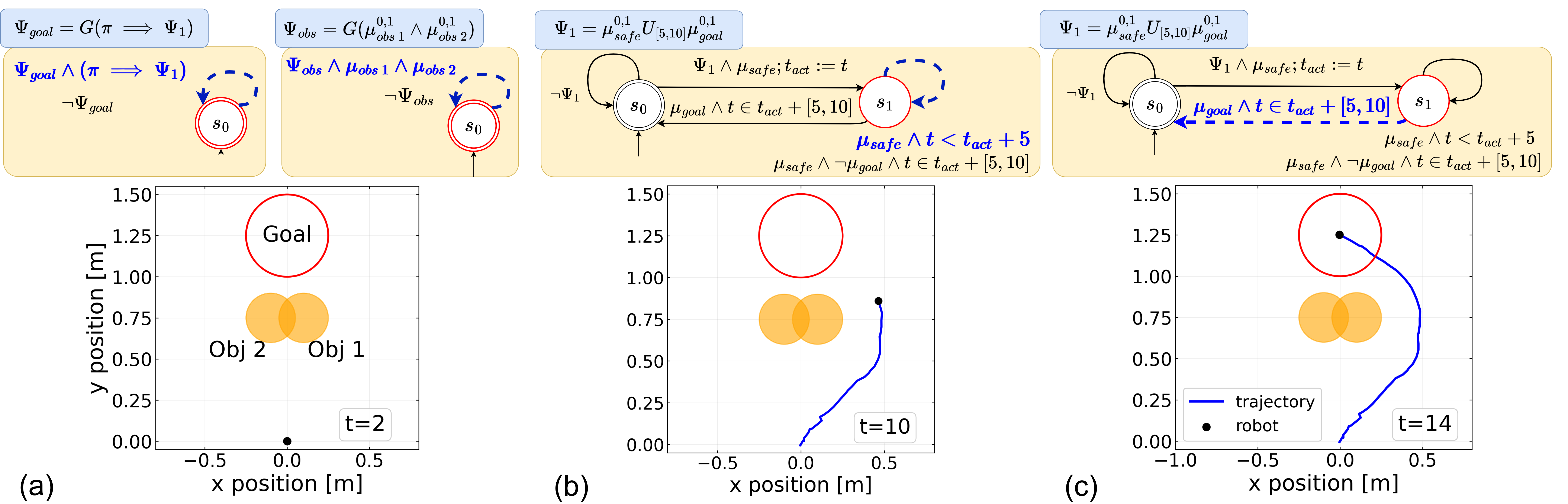}
  \caption{
  Example~\ref{exm:running}, the robot needs to avoid two obstacles while reaching the goal in 5 to 10 seconds after receiving $\event$.  
  (a) We initialize two BTAs for $G(\event\implies\spec_1)$ and $G(\pred^{0,1}_{obj\ 1}\wedge\pred^{0,1}_{obj\ 2})$. 
  (b) The robot receives event $\event$ \edit{at $t=5.2$}, and we activate a new BTA representing $\spec_1=\pred^{0,1}_{safe} U_{[5, 10]} \pred^{0,1}_{goal}$ at $\kact=5.2$. 
  Since it is less than 5 seconds after receiving the event, we transition from $s_0$ to $s_1$, and we can only take the self loop in $s_1$ marked by a dashed blue arrow. 
  (c) When the robot reaches the goal within the time constraints, we transition back to $s_0$, which is an accepting state in this BTA. 
  }
  \label{fig:example}
\end{figure*}

\begin{example}
\label{exm:running}
Consider a robot moving in a 2D circular workspace with the following specifications: 
\begin{equation}
\begin{aligned}
\spec=G(\event\Rightarrow (\pred^{0,1}_{safe} U_{[5, 10]} \pred^{0,1}_{goal}))\wedge G(\pred^{0,1}_{obj\ 1}\wedge
\pred^{0,1}_{obj\ 2})
\label{eq:ex1}   
\end{aligned}
\end{equation}
The specification requires that the  robot stay in the workspace and reach the goal within 5 to 10 seconds after an event $\pi$ is triggered, while avoiding collisions with two columns, obj 1 and obj 2. 
The predicate functions are the safe workspace $\predFnx{\pred_{safe}}{\cnfg}:=10 - ||\cnfg-(0,0)||_2$, the goal $\predFnx{\pred_{goal}}{\cnfg}:=0.25 - ||\cnfg-(0,1.25)||_2$, and (staying clear of) both columns $\predFnx{\pred_{obj 1,2}}{\cnfg}:=||\cnfg-(\pm0.1,0.75)||_2 - 0.15$.  The locations of the goal and the columns are visualized in Fig.~\ref{fig:example}-(a). 
\end{example}

\begin{figure}[!ht]
  \includegraphics[width=1.0\linewidth]{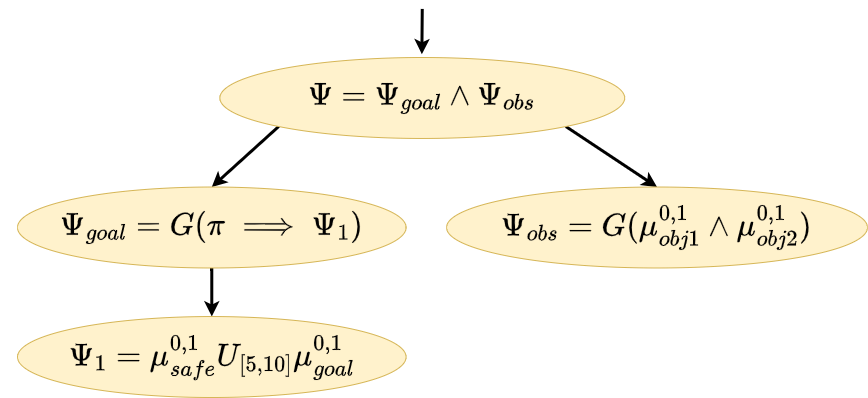}
  \caption{Example 2: The syntax tree for the specification $\spec=G(\event\Rightarrow (\pred^{0,1}_{safe} U_{[5, 10]} \pred^{0,1}_{goal}))\wedge G(\pred^{0,1}_{obj\ 1}\wedge\pred^{0,1}_{obj\ 2})$.}
  \label{fig:example_ast}
\end{figure}

Suppose the robot is at $(0,0)$ and $\event$ has not yet been triggered. We construct a syntax tree (Fig.~\ref{fig:example_ast})
from the abstracted EvSTL specification, containing temporal subformulas: $\spec_{obs}=G(\pred^{0,1}_{obj\ 1}\wedge\pred^{0,1}_{obj\ 2})$, $\spec_{goal}=G(\event\implies\spec_{1})$, and $\spec_{1}=\pred^{0,1}_{safe} U_{[5,10]} \pred^{0,1}_{goal}$.  The root node is a conjunction of two temporal subformulas: $\spec_{obs}$ and $\spec_{goal}$. The latter has a leaf node $\spec_{1}$. From the root, we initialize two BTAs: one for $\spec_{goal}$ and one for $\spec_{obs}$, as shown in Fig.~\ref{fig:example}-(a). The only allowed transitions in the BTAs are labeled with $\event\implies\spec_1$ in $\spec_{goal}$ (enabling $\spec_1$ whenever $\event$ occurs) and $\pred_{obs}$ in $\spec_{obs}$ (requiring the robot to always avoid obstacles).

Fig.~\ref{fig:example}-(b) illustrates the situation a few moments after the robot receives an event at \edit{$\tc=5.2$}. The transition $\event\implies\spec_1$ indicates that $\spec_1$ must be satisfied, so we activate the BTA representing $\spec_1$.  In that BTA, we can take the transition $\spec_1\wedge\pred_{safe}$ to go from $s_0$ to $s_1$ and set $\kact$ to be $\edit{5.2}$, creating an obligation.  At \edit{$\tc=10$}, we remains at $s_1$ via the dashed blue transition.  Resolving the obligation requires eventually taking the transition back to $s_0$.

In Fig.~\ref{fig:example}-(c) \edit{(8.8 seconds after $\tc_{act}$)}, the robot successfully synthesizes a trajectory to the goal region and is able to take the dashed blue transition back to $s_0$ in $\spec_1$. Thus, this obligation is resolved.

\subsection{Robustness score of partial trajectories}
\label{sec:parital}

In general, computing the robustness of a signal with respect to an STL formula requires a signal longer than the formula’s maximum time interval. For reactive tasks, especially under a receding horizon control (RHC) setting, we must define robustness for a partial trajectory that has neither satisfied nor violated the specification yet. For example, if a robot must reach an exit within one minute, it has neither succeeded nor failed at 10 seconds if it is still moving toward the exit. In this case, it is useful to evaluate whether the partial plan leads toward a more robust trajectory.

{Similar to~\cite{ilyes_receding_2025}, we incorporate  robust satisfaction intervals (RoSI)~\cite{deshmukh_robust_2017}, which bounds the robustness of a partial signal by assuming that predicate values beyond the horizon can instantly attain their maximum or minimum.  In addition to our use of component BTAs to track obligation changes, our key distinction with respect to~\cite{ilyes_receding_2025} lies in observing that, in robotics, predicate values evolve gradually due to physical constraints. Therefore, instead of assuming instantaneous changes, we extend partial signals according to the robot’s dynamics and control bounds.}

We define two robustness scores for a partial trajectory $\apath_{k_0+\horizon}$, synthesized at $k_0$.  \textit{Stand-still robustness} $\stRobProspLB{\obliBool}{\apath_{k_0+\horizon}}{k}$ assumes the robot and environment remain fixed beyond the horizon, keeping predicate values constant, as in Eq.~\ref{eq:pred_par_traj_nom}. It measures progress toward current obligations: a negative value means the robot must still move to satisfy the specification. 

\begin{equation}
\begin{aligned}
&\stRobProspLB{\pred}{\apath_{ k _0+\horizon}}{ k } =\begin{cases}
    \stRob{\pred}{\apath_{ k _0+\horizon}}{ k }, &  k \leq k _0+\horizon \\
    \stRob{\pred}{\apath_{ k _0+\horizon}}{ k _0+\horizon}, & k > k_0+\horizon
\end{cases}
\label{eq:pred_par_traj_nom}   
\end{aligned}
\end{equation}

{\textit{Upper-bound robustness} $\stRobProspUB{\obliBool}{\apath_{k_0+\horizon}}{k}$ reflects the robot’s best-case potential to satisfy the specification; a negative value indicates that the task cannot be completed. For each predicate in the obligations $\obliBool$, we use prediction heuristics to estimate how predicate function values may evolve beyond the planning horizon $\horizon$ up to the \textit{specification horizon}. In this work, we assume that each predicate function grows linearly until reaching its maximum.  For example, consider a holonomic mobile robot in a 2D workspace and a circular predicate. Under our heuristic, the upper-bound robustness corresponds to moving directly toward or away from the circle’s center at maximum speed. Although the heuristic becomes less accurate when predicates require the robot to move in different directions (the robot cannot increase the robustness value for both predicates simultaneously) 
or when the robot has non-holonomic constraints, its simplicity enables analytic evaluation of the predicted space-time robustness with constant-time complexity. More accurate heuristics, potentially based on recent developments in reachable set computations of a dynamic system~\cite{yu_model_2024}, could improve the estimate, at the cost of increased computation.}

\edit{
Stand-still and upper-bound robustness for an STL formula can be computed via Eq.~\ref{eq:robustness}, and extended to obligations via rules defined in Sec.~\ref{sec:rhc}, \textbf{Robustness of obligations}, by substituting the base-case robustness of $\pred$ with either $\stRobProspLB{\pred}{\apath_{k_0+\horizon}}{k}$ or $\stRobProspUB{\pred}{\apath_{k_0+\horizon}}{k}$.
This allows us to construct $\stRobProspLB{\obliBool}{\apath_{k_0+\horizon}}{k}$ and $\stRobProspUB{\obliBool}{\apath_{k_0+\horizon}}{k}$.
Similar to~\cite{deshmukh_robust_2017}, when the partial trajectory's horizon grows beyond the {specification horizon}, the definition falls back to regular STL robustness score.
}

\subsection{Refining Upper-Bound Robustness}
\label{sec:focus}
When the planning horizon $\horizon$ is too short, upper-bound robustness over a conjunction of Until obligations can give an over-optimistic estimate. 
\edit{
Consider a robot with two obligations $\ob_1=(F_{[0,15]}\pred_1, \kactOf{1}=0)$ and $\ob_2=(F_{[0,15]}\pred_2, \kactOf{2}=0)$, both activated at $\kact=0$.  
If the partial trajectory length $k_0+\horizon<15$ and $\pred_1,\pred_2$ lie in different directions, a trajectory that ends in a location between both goals (without satisfying either) may yield higher upper-bound robustness than moving toward one location. 
}
This happens because the calculation incorrectly assumes both $\pred_1$ and $\pred_2$ can grow maximally at the same time (thus, staying in the middle of the two can still achieve high upper-bound robustness), even though the robot can only move toward one of them. 

\edit{
To avoid this, at $k_0$ we choose one obligation to resolve first at some $k_i>k_0+\horizon$ beyond the planning horizon.
} 
We then evaluate the robustness of the remaining obligations on the extended trajectory $\apath_{k_i}$ instead of $\apath_{k_0+\horizon}$.  This prevents over-approximation since only predicates in $\ob_i$ are allowed to grow maximally between $k_0+\horizon$ and $k_i$.
For obligations $\obli$ under $\obliBool$, given a partial trajectory $\apath_{k_0+\horizon}$ and assuming $\ob_i$ is first resolved at some future  step $k_i$, the focused upper-bound robustness is defined in Eq.~\ref{eq:focus_def}, where $\obliBool(\ob_i:=\top)$ replaces $\ob_i$ with True in $\obliBool$. 

\begin{equation}
\begin{aligned}
&\stRobProspFocus{\obliBool}{\apath_{k_0+\horizon}}{k_0}{i} = \\
&\quad\min\{\stRobProspUB{\ob_i}{\apath_{k_i}}{k_0},\stRobProspUB{\obliBool(\ob_i:=\top)}{\apath_{k_i}}{k_0}\}
\label{eq:focus_def}
\end{aligned}
\end{equation}

\edit{
We first estimate the satisfaction time $\td_{i}$ and configuration $\cnfgAt{k_i}$ for $\ob_i$ of the form $(\preds_1 U_{[a,b]}\preds_2, \kactOf{i})$ or $(G_{[a,b]}\preds_2, \kactOf{i})$.  $\td_{i}$ cannot be less than $a$ for Until and $b$ for Always.
}
Here, we approximate them using the remaining Euclidean distance to $\preds_2$ and the robot’s maximum speed.  The extended trajectory $\apath_{k_i}$ determines the upper-bound robustness score $\stRobProspUB{\ob_i}{\apath_{k_i}}{k_0}$ for the focus 
obligation $\ob_i$.  Using the same extended trajectory, the robustness upper bound for the remaining obligations, $\obliBool(\ob_i:=\top)$, becomes $\stRobProspUB{\obliBool(\ob_i:=\top)}{\apath_{k_i}}{k_0}$. This gives a tighter bound than $\stRobProspUB{\obliBool}{\apath_{k_0+\horizon}}{k_0}$, which assumes the highest possible robustness can be achieved directly from the last state in $\apath_{k_0+\horizon}$. Since the robot must satisfy both $\ob_i$ and the remaining obligations, the overall robustness is the minimum of these two values.

{Eq.~\ref{eq:focus_def} provides a more accurate estimate of a partial trajectory’s robustness by introducing two additional assumptions: (1) $\ob_i$ is visited first, and (2) $\apath_{k_i}$ describes how it is resolved.  The estimate may become inaccurate if either assumption is violated. For assumption (1), the range of paths explored by the RRT planner can be expanded so that different paths consider different $\ob_i$. For assumption (2), a more accurate heuristic or prediction model may be used to compute $k_i$ and $\apath_{k_i}$.   }

\edit{
For each branch considered by the RRT planner, we define the focus obligation $\activateFocus=\argmax_{\ob_i}\stRobProspFocus{\obliBool}{\apath_{k_0+\horizon}}{k_0}{i}$, indicating that continuing along the branch to satisfy $\activateFocus$ can achieve a higher robustness score than starting with another obligation. When multiple branches have identical robustness scores, we apply tie-breaking rules.  Ties can occur when predicates beyond the planning horizon have the same maximum predicate function value (e.g., circular goals with the same radius) or when a safety obligation dominates the overall upper-bound score. Given two partial trajectories (i.e., branches in the tree), we break the tie in the following order: (1) the larger number of obligations satisfied $|\activateFocusedSet|$; 
(2) if both branches focus on the same obligation $\activateFocus$ 
, the higher 
stand-still robustness $\stRobProspLB{\activateFocus}{\apath_{k_0+\horizon}}{k}$; and (3) the lower accumulated velocity and acceleration.
}

\begin{example}
\label{exm:conjunction}
\edit{
We continue the scenario introduced at the beginning of this section and consider a task requiring a robot moving in 1D to reach two regions in opposite directions: $\spec=F_{[0, 15]} \pred^{0,1}_{1}\wedge F_{[0, 15]} \pred^{0,1}_{2}$, where $\predFnx{1}{\cnfg}:=0.4-|x-1|$ 
and $\predFnx{2}{\cnfg}:=0.4-|x+1|$.
}
\end{example}

\begin{figure}[!ht]
  \includegraphics[width=1.0\linewidth]{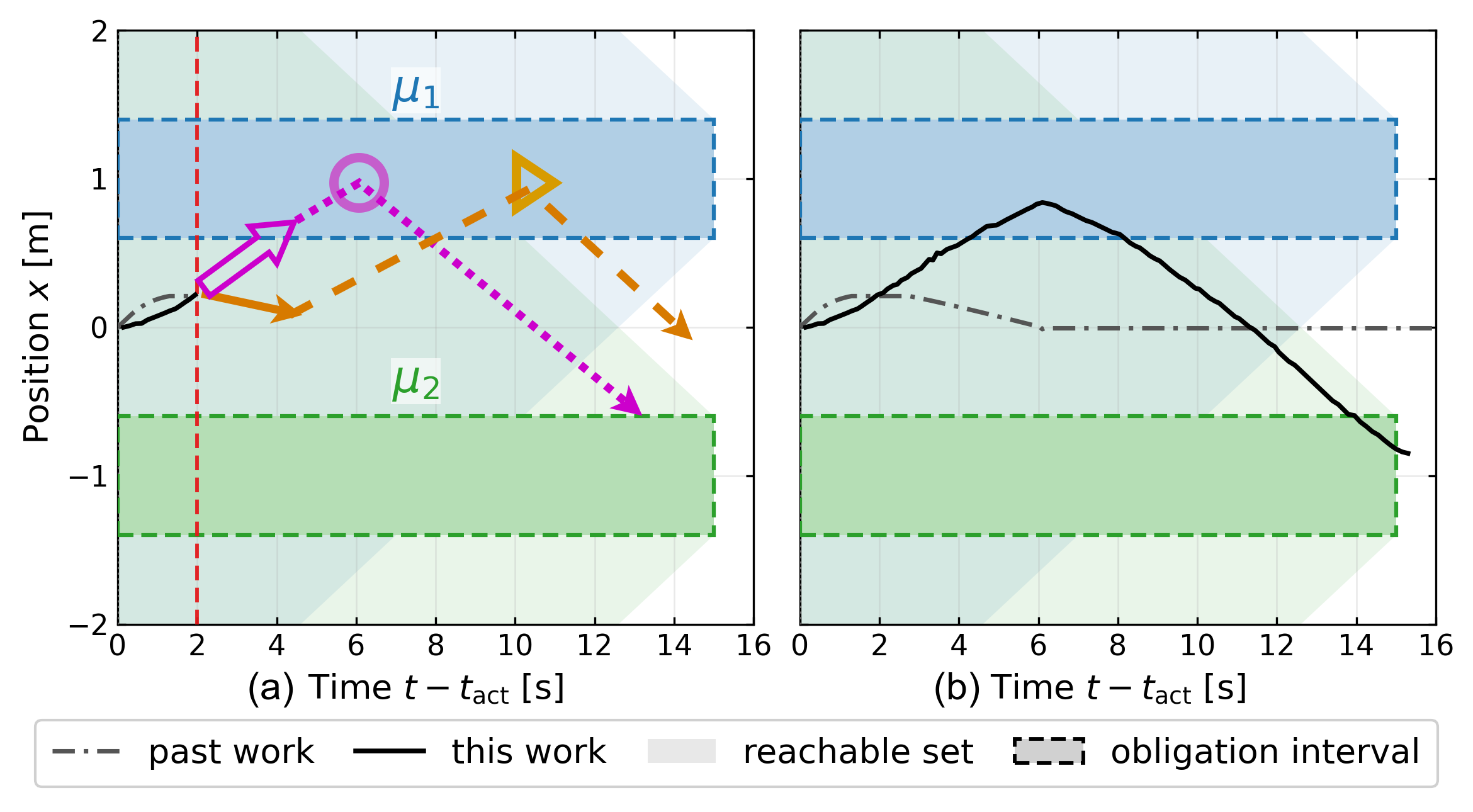}
  \caption{\edit{
  In Example~\ref{exm:conjunction}, the robot needs to reach both regions at $x=1$ and $-1$ before $t=15$ ($\spec=F_{[0, 15]} \pred^{0,1}_{1}\wedge F_{[0, 15]} \pred^{0,1}_{2}$). (a) Hallow magenta and solid orange arrow show two possible RHC plans at $t=2$. Without a focus obligation, the magenta plan always has upper-bound robustness less than or equal to that of the orange plan. Selecting $\ob_1=(F_{[0, 15]} \pred^{0,1}_{1},0)$ as the focus obligation and $\cnfgAt{\td_{1}}$ as the corresponding extended trajectory point (magenta circle and orange triangle for the magenta and orange plans, respectively) provides a tighter upper-bound robustness estimate and reveals that the orange plan is infeasible even in the best case (orange dashed line). (b) The planner successfully follows a trajectory similar to the magenta plan (black solid line). This example also shows that a CBF-based method can struggle when deciding when to satisfy an obligation: the planner from~\cite{gundana_event-based_2022} activates both CBFs simultaneously, fails to resolve the resulting conflict, and satisfies neither obligation.
  }
  }
  \label{fig:example_conjunctive}
\end{figure}

\edit{
Fig.~\ref{fig:example_conjunctive}-(a) shows two possible partial plans at $t=2$. The hollow magenta arrow depicts one possible way to complete the task by reaching $\pred^{0,1}_1$ and then $\pred^{0,1}_2$. However, optimizing the upper-bound robustness without assigning a focus obligation could lead to a plan similar to the solid orange arrow, since the upper-bound robustness is high for both obligations at the centers of two regions. By assigning $\ob_1=(F_{[0, 15]} \pred^{0,1}_{1},0)$ as the focus obligation, the upper-bound robustness is refined such that the robot can reach $\ob_2=(F_{[0, 15]} \pred^{0,1}_{2},0)$ only after reaching an estimated $\cnfgAt{\td_1}$ (magenta circle or orange triangle). For the solid orange plan, the robot can only follow the dashed yellow arrow in the best case and therefore fails to satisfy $\spec$. In contrast, the purple dotted arrow shows the refined upper-bound robustness of the hollow purple plan, which leads to positive robustness. Fig.~\ref{fig:example_conjunctive}-(b) shows that the synthesizer generates a similar plan (solid black line). Additionally, this scenario demonstrates the drawbacks of the CBF-based synthesizer~\cite{gundana_event-based_2022}: it activates the CBF controllers for both predicates simultaneously, causing them to pull the robot in opposite directions and ultimately leaving it stationary in the middle (gray dash-dotted line).
}

\subsection{Smoothing and Increasing Robustness of the RRT Path}
\label{sec:smooth}



\edit{In Algo.~\ref{code:01_Synthesizer}  Line~\ref{line:01_rrt}, the RRT returns a coarse path for the robot to follow; this path includes the focused obligation $\activateFocus$, the list of obligations that are satisfied by the path $\activateFocusedSet$, and the list of future obligations that must be satisfied in order to satisfy the full specification $\activateObliSet$.  Line~\ref{line:01_smooth} takes this path and smooths it to ensure dynamic feasibility; it also attempts to increase the robustness of the path.
} 

\edit{
We separate the reached obligations $\activateFocusedSet$ from $\activateObliSet$ 
because their stand-still robustness must remain positive throughout the smoothing optimization. Otherwise, the smoother could change the semantics of the path--which obligations are already satisfied--which could lead to unsatisfying paths. 
As a result, we define the smoother's objective as $\smoothObjective{\activateFocusedSet, \activateFocus, \activateObliSet}{\apath}{0}{\mathrm{focus}}=\min(\stRobProspFocus{\bigwedge_i\activateObli{i}\wedge\activateFocus}{\apath}{0}{\mathrm{focus}},\stRobProspLB{\bigwedge_i\activateFocused{i}}{\apath}{0})$, where $\activateFocused{i}\in\activateFocusedSet$ and $\activateObli{i}\in\activateObliSet$.
The resulting optimization problem is summarized in Eq.~\ref{eq:nlp}.  
$\stRobSym_0$ is the robustness score of the rough plan generated by the RRT.  $\setCntr$ denotes the robot’s control effort limits. 
$C$ allows the user to further trade off robustness against smoothness.
}

\edit{
\begin{equation}
\begin{aligned}
&\apath_{\td_0+\horizon}=\argmax_{\apath}{\smoothObjective{\activateFocusedSet, \activateFocus, \activateObliSet}{\apath}{0}{\mathrm{focus}}} \\
&\qquad\qquad +C\sum_{\dummytd=\td_0}^{\td_0+\horizon}{\dot{x}_{\dummytd}\stRobSampPer}\\
&\text{  s.t. }\\
&\qquad\smoothObjective{\activateFocusedSet, \activateFocus, \activateObliSet}{\apath}{0}{\mathrm{focus}}\geq \stRobSym_0 \\
&\qquad \forall \dummytd\in[\td_0,\td_0+\horizon],\cnfgAt{\dummytd+1}= \dynamic(\cnfgAt{\dummytd}, \cntrAt{\dummytd}),\cntrAt{\dummytd}\in\setCntr
\label{eq:nlp}
\end{aligned}
\end{equation}
}

\subsection{Analysis of the Control Synthesis Algorithm}

\textbf{Soundness and Completeness: } Following~\cite{deshmukh_robust_2017}, if the planning horizon is larger than the {specification horizon} (as defined in~\cite{dokhanchi_online_2014}), then as long as the motion planner finds a solution that satisfies the constraints, \edit{$\stRobProspUB{\obliBool}{\apath_{\td_0+\horizon}}{0}=\stRob{\obliBool}{\apath_{\td_0+\horizon}}{0}\geq0$}, the plan is sound.  When a smaller planning horizon $\horizon$ is used, since $\stRobProspUB{\obliBool}{\apath_{\td_0+\horizon}}{0}\geq\stRob{\obliBool}{\apath_{\td_0+\horizon}}{0}$, the algorithm will provide a control input that may, later on, result in the robot not being able to satisfy the task. 

\edit{Our algorithm for solving Eq.~\ref{eq:motion_planner_ps} is not complete.  To our knowledge, RRT and RRT* algorithms are not complete under STL costs or constraints. We note that Linard et al.~\cite{linard_real-time_2023} construct an accumulated STL score, which results in different semantics, therefore their completeness claim does not apply to our work. Furthermore, even if the RRT planner finds a solution, the subsequent smoothing process may not be feasible under dynamic constraints. 
As a remark, completeness guarantees for the current obligations $\obliBool$ (Eq.~\ref{eq:motion_planner_ps}) can be recovered by considering only space robustness, using a planning horizon longer than the {specification horizon}, and switching to other motion planners, such as~\cite{cardona_mixed_2023}.
}

\textbf{Complexity Analysis: }
The BTA-related computation is bounded by the number of events and predicates $|\ap| + |\predSet|$, the number of un-resolved obligations $|\obli|$, and the number of components $|\autoMap|$. In Algo.~\ref{code:01_Synthesizer}, the function $\code{ABSTRACT}$ computes  truth values for each proposition with cost $O(|\ap| + |\predSet|)$. The function $\code{BTA\_UPDATE}$ (line~\ref{line:01_btaudp}) requires $O(|\obli|\times|\autoMap|)$ time, as it iteratively updates obligations in $\obli$ and each obligation spawns at most $|\autoMap|$ obligations.

Our implementation for solving Eq.~\ref{eq:motion_planner_ps} has complexity depending on the controllable state dimension $n_{c}$, the required operation numbers to evaluate the boolean forumla over obligations $|\obliBool|$, 
the planning horizon $\horizon$, and the iteration limits of the RRT and nonlinear programming solvers, denoted by $n_{RRT}$ and $n_{NLP}$, respectively. 
\edit{
The function $\code{RRT\_UPDATE}$ has worst-case time complexity $O(n_{RRT}(\log(n_{RRT})+|\obli|\times|\obliBool|))$, since each RRT iteration performs a nearest-neighbor search in $O(\log(n_{RRT}))$~\cite{karaman_sampling_2011} and evaluates the robustness function in $O(|\obliBool|)$ for each of at most $|\obli|$ possible focus obligations.
}
The complexity of the function $\code{SMOOTHER}$ depends on the solver used. Using IPOPT~\cite{Curtis2012}, the dominant cost arises from solving a linear system whose worst-case complexity is cubic in the number of variables. Hence, the overall cost is bounded by $O(n_{NLP}(\horizon n_{c})^3)$. The function $\code{RRT\_ADD\_NODE}$ requires $O(\horizon)$ time to insert the $\horizon$ newly generated nodes into the tree, and the low-level controller may convert the plan to control signals in $O(1)$ time (e.g., using tracking controllers from~\cite{siciliano_robotics_2009}).

Therefore, the overall complexity of one iteration of the main loop is \edit{$O(|\ap| + |\predSet|+|\obli||\autoMap|+n_{RRT}(log (n_{RRT})+|\obli||\obliBool|)+n_{NLP}(\horizon n_{c})^3)$}, which is polynomial in all variables.  However, several factors require attention. The hyperparameters $n_{RRT}$ and $n_{NLP}$ typically increase with the complexity of the obligations and the planning horizon, and, to the best of our knowledge, analytical bounds on iteration numbers for general motion-planning or nonconvex optimization problems are unavailable. In addition, the number of obligations to be resolved affects the complexity: repeatedly triggered events or obligations requiring long resolution times may lead to a large number of active obligations. Although beyond the scope of this work, introducing \textit{interval semantics}~\cite{brihaye_mightyl_2017} can bound the number of spawned obligations and mitigate this issue.

\textbf{Choice of Motion Planner:} Our main contributions in this work are the proposed space-time robustness and the BTA-based framework for synthesizing control from EvSTL specifications. To solve Eq.~\ref{eq:motion_planner_ps}, we extend the sampling-based planning approach of~\cite{linard_real-time_2023, sewlia_cooperative_2023} and enforce robot dynamic constraints by optimizing the planned path. 
\edit{
We propose a customized RRT 
planner because our problem requires support for space-time robustness and a receding-horizon control (RHC) scheme with partial trajectory robustness to accommodate the repeated replanning required by EvSTL tasks.
Both aspects are non-trivial to formulate as constraints or cost functions for existing solver back-ends.
Under our robustness definitions for obligations and without encoding either partial trajectory robustness or space-time robustness,
other methods for motion planning with STL robustness optimization, such as~\cite{linard_real-time_2023,pant_smooth_2017, cardona_mixed_2023, sewlia_cooperative_2023}, can be used instead.
}
These approaches offer different engineering trade-offs: mixed-integer programming–based methods provide optimality guarantees, sampling-based planners are often computationally efficient in practice, and gradient-descent–based planners converge quickly to a local minimum but rely on good initializations.


\section{Demonstration}
\label{sec:demo}
We present simulation demonstrations to illustrate the effects of $\stscale$ and $\stconst$ on robot trajectories, and we present a complex example showing divergent robot behavior due to the choice of $\stscale$ and $\stconst$, also shown in the accompanying video.  For determining the distance between the robot and polygonal shapes used in the simulation, we use the openGJK library~\cite{montanari_opengjk_2018}.

We consider a discrete double-integrator system described by Eq.~\ref{eq:dynamic}, where $\vec{p}$ is the 2-D position vector, $\vec{v}$ is the 2-D velocity vector, and $\vec{a}$ is the 2-D acceleration vector, all expressed in the inertial frame.  %
\edit{
Under acceleration and speed limits, we can generate a smooth trajectory that a differential-drive mobile robot can follow.  The path tracking can be done by established techniques, such as differential flatness (see~\cite{siciliano_robotics_2009}, Chapter 11.5.2).
}
In the demonstration, we impose the control constraints $\|\vec{v}\|_\infty < 0.4$ and $\|\vec{a}\|_\infty < 0.15$. 

{
\begin{equation}
\begin{aligned}
\begin{bmatrix}
    \vec{p} \\
    \vec{v}
\end{bmatrix}_{k+1}
=
\begin{bmatrix}
    1 & \stRobSampPer \\
    0 & 1
\end{bmatrix}
\begin{bmatrix}
    \vec{p} \\
    \vec{v}
\end{bmatrix}_{k} + 
\begin{bmatrix}
    0 \\
    \stRobSampPer
\end{bmatrix}
\vec{a}_{k}
\label{eq:dynamic}   
\end{aligned}
\end{equation}
}

\subsection{Effect of \texorpdfstring{$\stscale$}{beta} on robot behaviors - predicate prioritization }
\label{sec:sim_bt_comp}

\begin{figure}[!ht]
  \centering
  \includegraphics[width=0.7\linewidth]{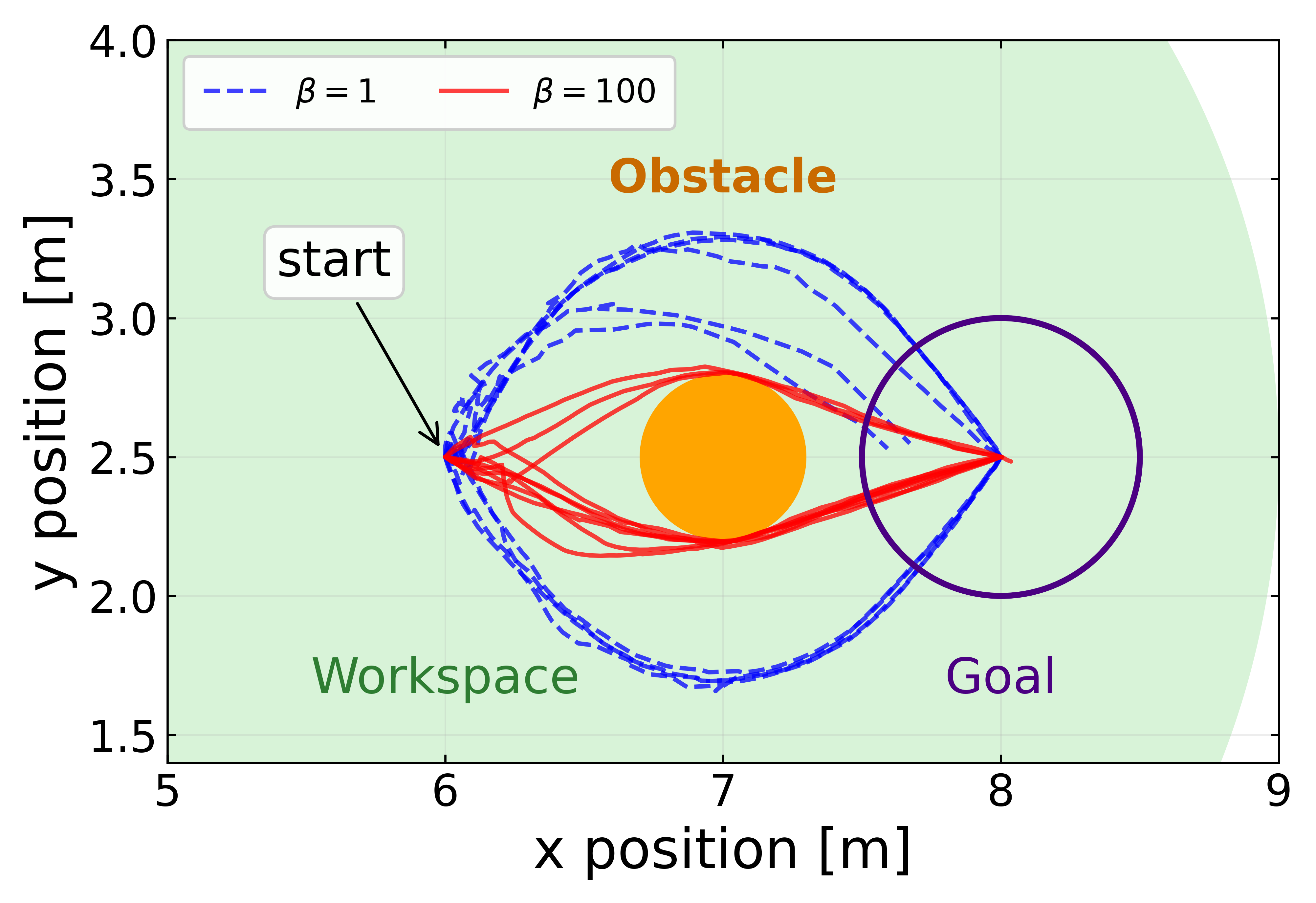}
  \caption{Comparing trajectories generated when the robot is controlled by the same specification with different $\stscale$ for the obstacle.
  }
  \label{fig:bt_compare_traj}
\end{figure}

We present an example demonstrating how prioritizing one predicate over another can be achieved by assigning different values to $\stscale$. The different behaviors of the robot are due to the different resulting robustness scores used to synthesize the control.
\begin{example}
The robot must reach a goal region between 6 and 11 seconds while staying in the workspace and avoiding the obstacle. The obstacle, goal region, and the workspace are shown in Fig.~\ref{fig:bt_compare_traj}.
The specification is $$\specSTL =  
(\pred^{0,100}_{WS} U_{[6, 11]} \pred^{0.99,1}_{Goal}) \wedge (G_{[0, \infty]}\pred^{0,\stscale}_{Obstacle})$$
\end{example}

From Fig.~\ref{fig:bt_compare_traj}, we observe that setting a higher $\stscale$ for $\pred^{0,\stscale}_{Obstacle}$ causes the robot to move closer to the obstacle. 
\edit{
For example, with $\stscale=100$, the robot's minimal predicate function value for $\mu_{Obstacle}$ is 0.0028 meters (median over each run), compared to 0.47 meters when $\stscale=1$.  We compare the median values because the probabilistic nature of the RRT planner can produce outliers.
}

\subsection{Effect of \texorpdfstring{$\stconst$}{gamma} on robot behavior - space vs. time}
\label{sec:sim_st_comp}

\begin{figure}[!ht]
  \centering
  \includegraphics[width=1.0\linewidth]{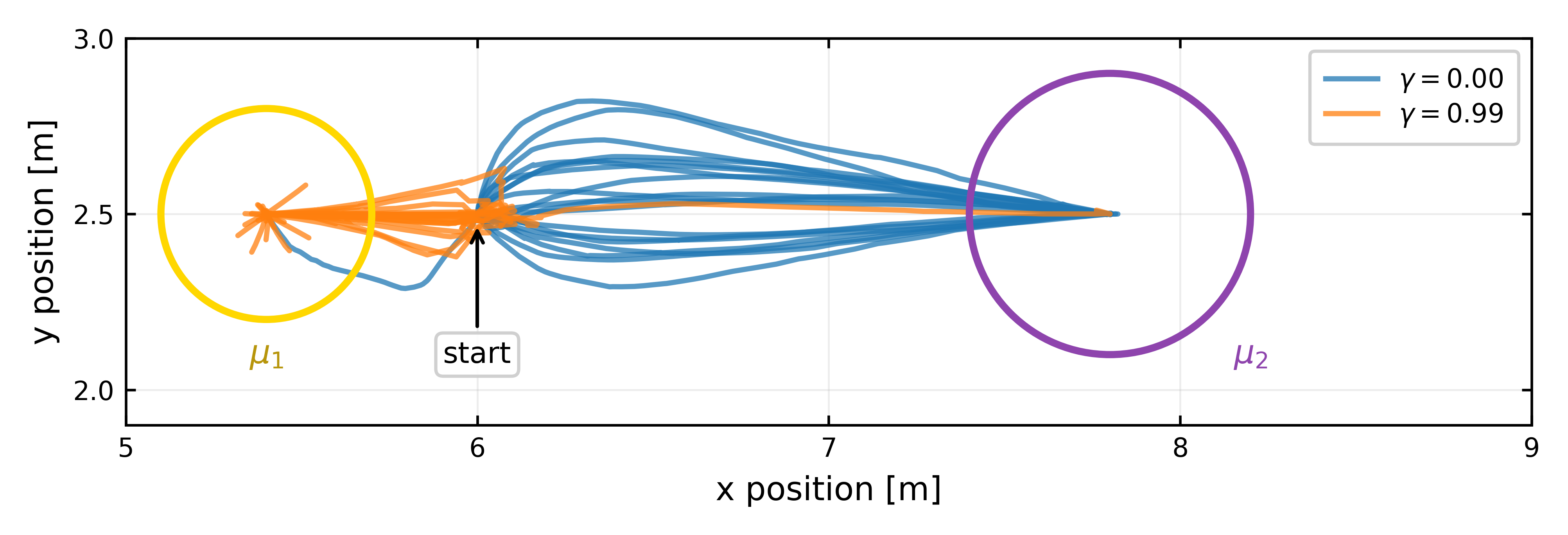}
  \caption{Comparing trajectories generated when the robot is controlled by the same specification with different $\stconst$.  The area shown in the plot is fully contained within the workspace.}
  \label{fig:st_compare_traj}
\end{figure}

We demonstrate how varying $\stconst$ for predicates in a specification can lead the robot to pursue different behaviors. 
\begin{example}
\label{exm:gamma}
The robot has two available docking stations; one requires less precision, while the other is closer to the robot. The robot must reach a charging station between 6 and 9 seconds, and must remain in the workspace. The locations and sizes of the two charging stations are visualized in Fig.~\ref{fig:st_compare_traj}. 
The specification is 
$$\specSTL = \pred^{0,100}_{WS} U_{[6,9]}\pred_{1}^{\stconst,1} \vee \pred^{0,100}_{WS} U_{[6,9]}\pred_{2}^{\stconst,1}$$ 
\end{example}

We generate the control for the robot using sampling-based methods; as such, trajectories starting from the same initial position but using different randomization seeds will exhibit different trajectories.
If $\stconst = 0.99$ for $\pred_{1}^{\stconst,1}$ and $\pred_{2}^{\stconst,1}$, the robot consistently prioritizes the closer goal ($\pred_{1}^{\stconst,1}$) because a higher $\stconst$ emphasizes the temporal aspect of robustness (\edit{Orange} lines, Fig.~\ref{fig:st_compare_traj}). If $\stconst = 0$, the robot consistently goes to $\pred_{2}^{\stconst,1}$ due to the higher potential space robustness (\edit{Blue} lines, Fig.~\ref{fig:st_compare_traj}). 
Additionally, $\stscale$ of $\pred^{0,100}_{WS}$ is set to $100$ to prioritize $\pred_{1}^{\stconst,1}$ and $\pred_{2}^{\stconst,1}$.

\begin{figure}[!ht]
  \centering
  \includegraphics[width=1.0\linewidth]{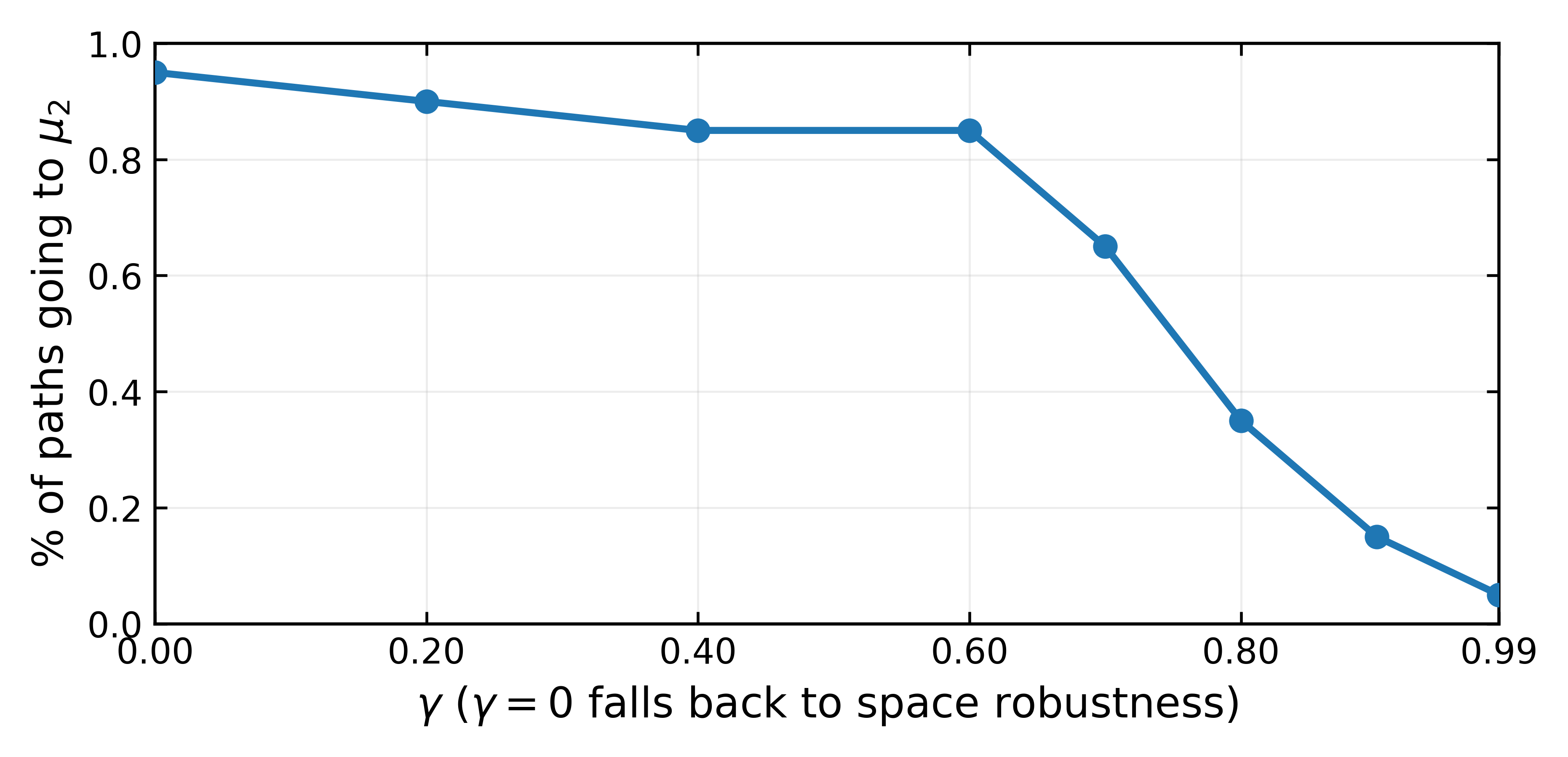}
  \caption{
  \edit{
  The percentage of paths for which the robot selects the larger goal, $\mu_2$, in Example~\ref{exm:gamma}, as a function of $\stconst$.  Each data point corresponds to 20 runs of the algorithm.
  }
  }
  \label{fig:gamma_sweep}
\end{figure}

\edit{
We use this example to visualize the sensitivity to $\stconst$.
Fig.~\ref{fig:gamma_sweep} shows the percentage of runs selecting $\pred^{0,1}_2$, the more spatially robust goal, for different values of $\stconst$ over 20 simulation runs per $\stconst$. At $\stconst=0$, the ratio is $95\%$ and remains above $80\%$ until $\stconst=0.7$, after which it begins to decrease.
This sweep allows the user to adjust $\stconst$ according to their preference. In this example, $\stconst>0.9$ favors faster task completion, whereas $\stconst<0.6$ favors greater spatial robustness. } 

\begin{figure*}[!ht]
  \includegraphics[width=1\linewidth]{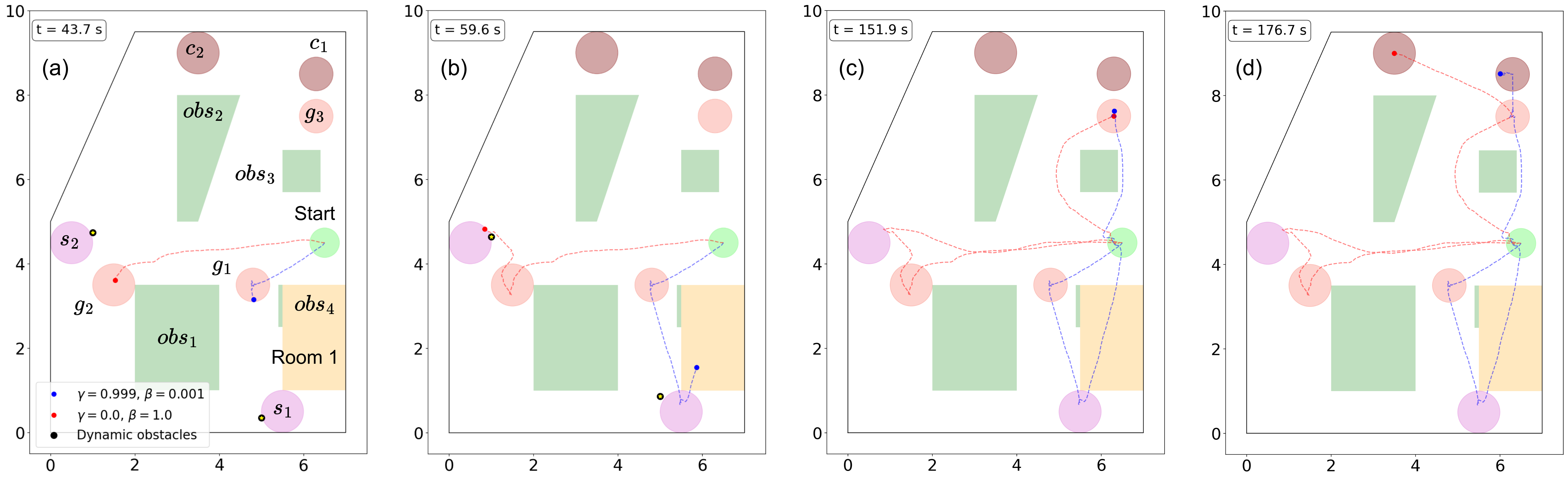}
  \caption{
  \edit{
  We demonstrate a robot task that includes reactions to two  events, \textit{clean} and \textit{charge} (Eq.~\ref{eq:demo_v4_spec}). 
  The robot’s planning horizon is $\horizon=10$ (11 seconds) and we compare two trajectories resulting from different choices of $\stconst$ and $\stscale$.
  (a) After receiving \textit{clean}, the robot prioritizing space-time robustness (blue) reaches the closer region $g_1$, while the one prioritizing space robustness selects region $g_2$ (red).
  (b) They choose between regions $s_1$ and $s_2$; since the robots previously chose different regions, each moves to the closer option. Each region is guarded by a moving obstacle. 
  (c) While returning to \textit{start}, the robot receives $charge$ and must move to region $g_3$. The space-time–robustness case (blue) takes a narrower path, while the space-robustness case (red) follows a longer route, further from the obstacle. 
  (d) Finally, the robot faces a choice similar to (a): the space-time–robustness case goes to the closer region $c_1$, while the space-robustness case selects the wider region $c_2$.
  }
  }
  \label{fig:demov4}
\end{figure*}

\subsection{Complex scenario with dynamic obstacles}

\edit{
To demonstrate the capability of the EvSTL synthesizer in a dynamic environment, we present a simulation with the specification listed in Eq.~\ref{eq:demo_v4_spec}: The robot responds to two events, \textit{clean} and \textit{charge}. Starting from \textit{start} location, upon receiving \textit{clean}, it must reach region $g_1$ or $g_2$ within 35 to 40 seconds while avoiding \textit{room 1}, then move to region $s_1$ or $s_2$ within 50 to 55 seconds from the time \textit{clean} was detected. Both $s_1$ and $s_2$ are guarded by two moving obstacles. Finally, the robot must return to \textit{start} at 90 seconds and remain there for 5 seconds. When \textit{charge} occurs, the robot must stay in $g_3$ from 35 to 40 seconds while avoiding the static obstacle $obs_3$, and then proceed to $c_1$ or $c_2$ within 60 
to 65 seconds. Throughout the execution, the robot must avoid collisions with obstacles.
}

\edit{
We define $dist(\text{object}, \cnfg)$ as the Euclidean distance between the robot and a polygonal object. The predicates are: 
$\pred^{0,1}_{\text{room 1}}:=dist(\text{room 1}, \cnfg)$, 
$\pred^{0,3}_{obs_1}:=dist(obs_1, \cnfg)$, 
$\pred^{0,1}_{obs_i}:=dist(obs_i, \cnfg),i\in\{2,3,4\}$, 
$\pred^{\stconst,3\stscale}_{start}:=0.35 - ||\cnfg-(6.5, 4.5)||_2$, 
$\pred^{\stconst, \stscale}_{g_1}  :=0.40 - ||\cnfg-(4.8, 3.5)||_2$, 
$\pred^{\stconst, \stscale}_{g_2}  :=0.50 - ||\cnfg-(1.5, 3.5)||_2$, 
$\pred^{\stconst,3\stscale}_{s_1}  :=0.50 - ||\cnfg-(5.5, 0.5)||_2$, 
$\pred^{\stconst,3\stscale}_{s_2}  :=0.50 - ||\cnfg-(0.5, 4.5)||_2$, 
$\pred^{\stconst, \stscale}_{g_3}  :=0.40 - ||\cnfg-(6.3, 7.5)||_2$, 
$\pred^{\stconst, \stscale}_{c_1}  :=0.40 - ||\cnfg-(6.3, 8.5)||_2$, 
$\pred^{\stconst, \stscale}_{c_2}  :=0.50 - ||\cnfg-(3.5, 9.0)||_2$, 
$\predST_{\text{dynamic obstacle i}}:=0.1 - ||\cnfg - \cnfg_{\text{dynamic obstacle i}}||_2,i\in\{1,2\}$. 
} 

\edit{
\begin{equation}
\begin{aligned}
&\spec=\spec_{\text{clean}}\wedge\spec_{\text{charge}}\wedge\spec_{\text{obstacle}}\wedge\spec_{\text{dynamic obstacles}}\\
&\spec_{\text{clean}}= G(clean\implies \\ 
&\quad (\pred^{0,1}_{\text{room 1}}U_{[35,40]}\predST_{g_1}\vee\pred^{0,1}_{\text{room 1}}U_{[35,40]}\predST_{g_2})\wedge\\
&\quad (F_{[50,55]}\pred^{\stconst,3\stscale}_{s_1}\vee\pred^{\stconst,3\stscale}_{s_2})\wedge \\
&\quad (G_{[90,95]}\pred^{\stconst,3\stscale}_{start})) \\
&\spec_{\text{charge}}= G(charge\implies \\ 
&\quad G_{[35,40]}(\pred^{\stconst,\stscale}_{g_3})\wedge \\
&\quad (F_{[60,65]}\pred^{\stconst,\stscale}_{c_1}\vee F_{[60,65]}\pred^{\stconst,\stscale}_{c_2}))\\
&\spec_{\text{obstacle}}=G(\pred^{0,3}_{obs_1}\wedge\bigwedge_{i\in\{2,3,4\}}\pred^{0,1}_{obs_i}) \\
&\spec_\text{dynamic obstacles}=\bigwedge_i G_{[0,100]}(\pred^{0, 1}_\text{dynamic obstacle i}) \\
\label{eq:demo_v4_spec}   
\end{aligned}
\end{equation}
}

\edit{
We activate \textit{clean} at $t=5.4$ and \textit{charge} at $t=115.3$, and consider two scenarios: one where the robot emphasizes space-time robustness by setting $\stconst=0.999$ and $\stscale=0.001$ in Eq.~\ref{eq:demo_v4_spec} (blue trajectory in Fig.~\ref{fig:demov4}, $\apath_{st}$), and another where it emphasizes space robustness with $\stconst=0$ and $\stscale=1$ (red trajectory Fig.~\ref{fig:demov4}, $\apath_{s}$). 
In both cases, the obstacles are assigned constant space-robustness parameters $\stconst=0,\stscale$. The two trajectories are shown in Fig.~\ref{fig:demov4} and in the supplementary video.
}

\edit{
We compare the resulting space and space-time robustness of each specification component under different $\stconst,\stscale$. 
When choosing between $\ob_{g_1}(\stconst,\stscale)=(\pred^{0,1}_{\text{room 1}}U_{[35,40]}\predST_{g_1},5.4)$ and $\ob_{g_2}(\stconst,\stscale)=(\pred^{0,1}_{\text{room 1}} U_{[35,40]} \predST_{g_2}, 5.4)$, prioritizing space-time robustness leads to $\varrho(\ob_{g_1}(0.999,0.001),\apath_{st},0)=0.095$ by selecting the closer $g_1$ and reaching it at $t=10.7$, compared with $\varrho(\ob_{g_2}(0.999,0.001),\apath_{s},0)=0.012$, which is reached at $t=41.7$. This comes at the cost of lower space robustness: $\varrho(\ob_{g_1}(0,1),\apath_{st},0)=0.15$ vs. $\varrho(\ob_{g_2}(0,1),\apath_{s},0)=0.49$.
}

\edit{
When satisfying $\ob_{g_3}(\stconst,\stscale)=(G_{[35,40]}\predST_{g_3},115.3)$ with space-time robustness, the robot reaches $g_3$ roughly 19 seconds earlier by taking the narrower route. This results in higher space-time robustness, with $\varrho(\ob_{g_3}(0.999,0.001),\apath_{st},0)=0.073$ vs. $\varrho(\ob_{g_3}(0.999,0.001),\apath_{s},0)=0.029$, but lower space robustness, with $\varrho(\ob_{g_3}(0,1),\apath_{st},0)=0.099$ vs. $\varrho(\ob_{g_3}(0,1),\apath_{s},0)=0.40$.
}

\edit{
The selection between $\ob_{c_1}(\stconst,\stscale)=(F_{[60,65]}\predST_{c_1},115.3)$ and $\ob_{c_2}(\stconst,\stscale)=(F_{[60,65]}\predST_{c_2},115.3)$ exhibits the same behavior as the comparison between $\ob_{g_1}$ and $\ob_{g_2}$. The space-time robustness scores are $\varrho(\ob_{c_1}(0.999,0.001),\apath_{st},0)=0.054$ vs. $\varrho(\ob_{c_2}(0.999,0.001),\apath_{s},0)=0.019$, whereas the corresponding space robustness scores are $\varrho(\ob_{c_1}(0,1),\apath_{st},0)=0.24$ vs. $\varrho(\ob_{c_2}(0,1),\apath_{s},0)=0.50$.    
The results of three distinct decisions are summarized in Tab.~\ref{tab:demo_rob_compare}, where finish time is defined as the time when the robot reaches the goal it chooses.
}

\begin{table}[!ht]
    \begin{center}
    \begin{tabular}{
        | m{7em} || m{5em} | m{5em} | m{5em} |
    }
        \hline 
        Decision & Between $g_1$ and $g_2$ &  Going to $g_3$ & Between $c_1$ and $c_2$ \\
        \hline \hline
        Space time robustness of $\apath_{st}$ & 0.095 & 0.073 & 0.054 \\ 
        \hline 
        Space time robustness of $\apath_{s}$  & 0.012 & 0.029 & 0.019 \\
        \hline \hline
        Space robustness of $\apath_{st}$ & 0.15 & 0.099 & 0.24 \\ 
        \hline 
        Space robustness of $\apath_{s}$  & 0.49 & 0.40 & 0.50 \\
        \hline \hline
        $\apath_{st}$ finish time & 10.7 & 128.8 & 157.4 \\
        \hline 
        $\apath_{s}$ finish time & 41.7 & 147.5 & 169.5 \\
        \hline 
    \end{tabular}
    \end{center}
    \caption{
    \edit{
    Robustness scores for different decisions. $\apath_{st}$ is the blue robot and $\apath_{s}$ is the red robot in Fig~\ref{fig:demov4}. 
    }
    }
    \label{tab:demo_rob_compare}
\end{table}

\subsection{Physical Robot Demonstration}
\edit{
We demonstrate our synthesizer on a Jackal~\cite{jackal} mobile robot, whose location is given by an Optitrack~\cite{optitrack} motion capture system. 
Eq.~\ref{eq:jackal_demo} captures the specifications: once the event $\event_1$ triggers, the robot must reach either $\pred^{0,1}_1$ or $\pred^{0,1}_2$ within 30 seconds.  Additionally, event $\event_2$ requires the robot to go to $\pred^{0,1}_3$ within 15 seconds.  The robot must always avoid the obstacle (the traffic cone). 
The geometric definition of the predicates are: $\pred^{0,1}_{\mathrm{obstacle}}:=||x-x_{\mathrm{obstacle}}||_2-0.4$, $\pred^{0,1}_1:=0.5-||x-(2,2)||_2$, $\pred^{0,1}_2:=0.3-||x-(-2,2)||_2$, and $\pred^{0,1}_3:=0.3-||x-(-2,0)||_2$.
}

\edit{
\begin{equation}
\begin{aligned}
\spec = &G(\event_1\Rightarrow(F_{[0,30]}\pred^{0,1}_1 \vee F_{[0,30]}\pred^{0,1}_2)) \wedge \\
&G(\event_2\Rightarrow F_{[0,15]}\pred^{0,1}_3) \wedge \\
&G_{[0,\infty]}\pred^{0,1}_{\mathrm{obstacle}}
\label{eq:jackal_demo}   
\end{aligned}
\end{equation}
}

\begin{figure}[!ht]
  \includegraphics[width=1\linewidth]{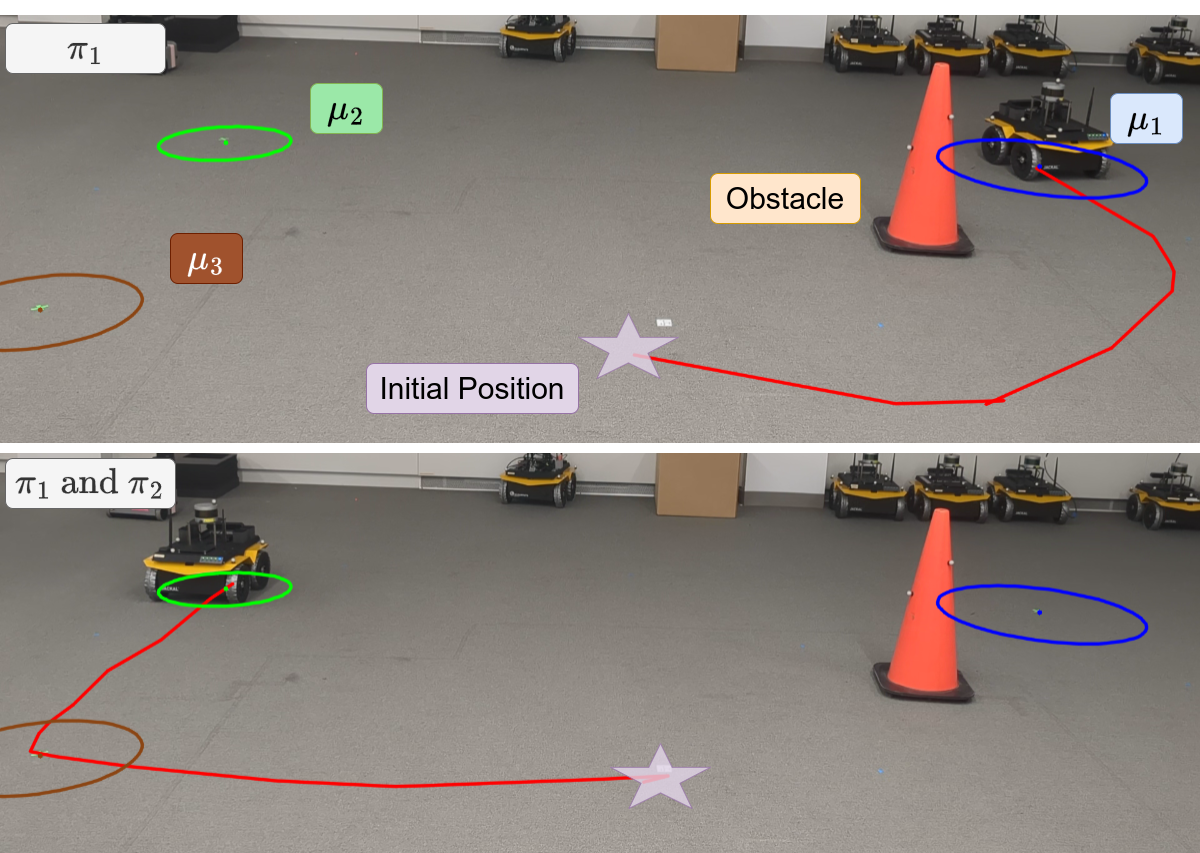}
  \caption{
  \edit{
  We demonstrate our synthesizer deployed on a mobile robot with the specification in Eq.~\ref{eq:jackal_demo}. 
  Top: the robot receives $\event_1$ and follows the red trajectory toward $\pred^{0,1}_1$ (blue circle) because it offers a larger margin and thus greater space robustness. Bottom: the robot receives $\event_1$ and $\event_2$ at the same time, requiring it to reach $\pred^{0,1}_3$ (brown circle) within 15 seconds. The robot goes to $\pred^{0,1}_3$ and then $\pred^{0,1}_2$ (green circle) because $\pred^{0,1}_1$ would be too far away to reach in time. 
  }
  }
  \label{fig:jackal_demo}
\end{figure}

\edit{
Fig.~\ref{fig:jackal_demo} visualizes the demonstration setups, initial position, predicates, and obstacle. We show two runs under different event timings. The synthesizer updates every 0.8 seconds, and the robot's speed is limited to 0.2 m/s. In case (a), the robot receives only $\event_1$ and selects $\pred^{0,1}_1$ (blue circle) because its radius of 0.5 provides a larger space margin, despite the obstacle between them. In case (b), the robot receives both $\event_1$ and $\event_2$. It first reaches $\pred^{0,1}_3$ and then $\pred^{0,1}_2$, since there is insufficient time to reach either $\pred^{0,1}_1$ or $\pred^{0,1}_2$ before $\pred^{0,1}_3$, while after reaching $\pred^{0,1}_3$, $\pred^{0,1}_1$ is too far away to reach in time.
}

\subsection{Benchmark}
\label{sec:benchmark}

\begin{figure*}[!ht]
  \includegraphics[width=1\linewidth]{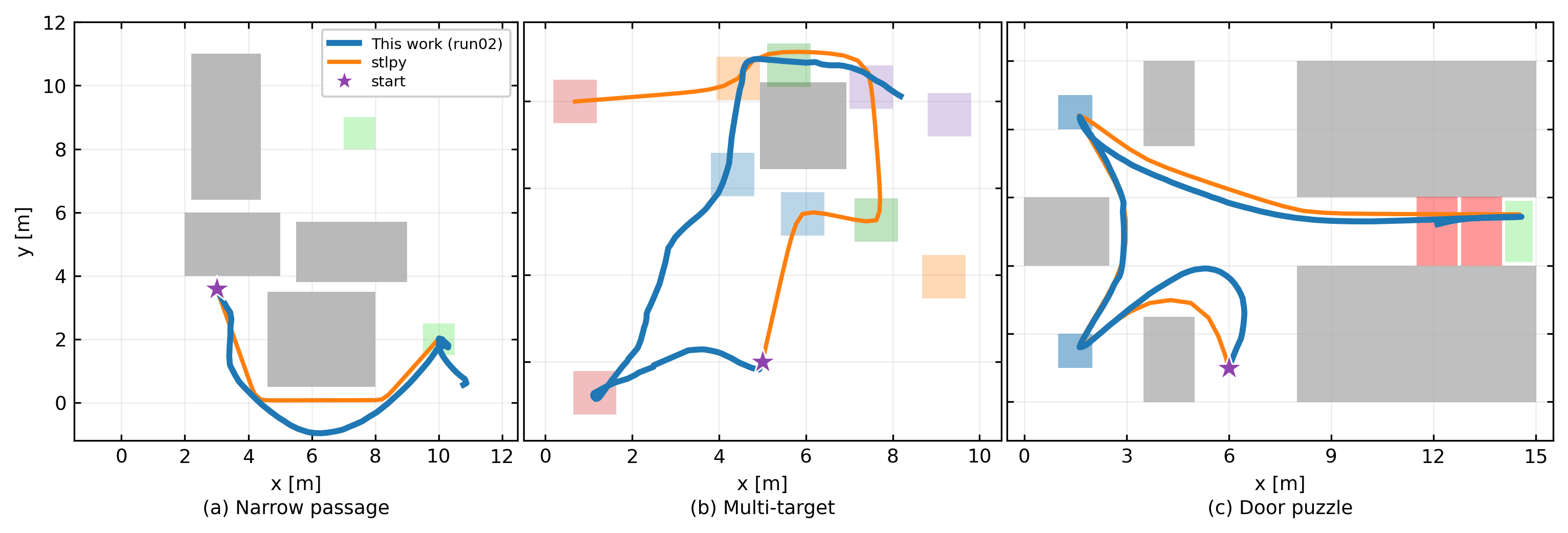}
  \caption{
  \edit{
  We compare our synthesis method with the MICP planner from~\cite{kurtz_mixed-integer_2022} across three cases. Each plot shows example trajectories generated by our method (blue lines) and by~\cite{kurtz_mixed-integer_2022} (orange lines). (a) \textit{Narrow passage}: The robot must avoid the gray blocks and reach one of the green regions. (b) \textit{Multi-target}: For each pair of goals (blue, orange, green, purple, and red), the robot must reach at least one while avoiding the gray obstacle. (c) \textit{Door puzzle}: The robot cannot pass through the red doors until it reaches the corresponding blue region to obtain the key. The robot must reach the green region while avoiding the gray obstacles. 
  }}
  \label{fig:benchmark}
\end{figure*}

\edit{
In this section, we compare our algorithm with a state-of-the-art STL model predictive control (MPC) algorithm (stlpy,~\cite{kurtz_mixed-integer_2022}). We choose this work because it represents a recent advance in encoding STL constraints as a mixed-integer programming problem and was shown to be more efficient than previous STL MPC algorithms. 
Although stlpy's formulation does not explicitly address reactive planning, i.e. reacting to events, we adapt their approach to replan whenever an event changes the set of obligations, 
as described in Sec.~\ref{sec:rhc}. 
}

\edit{
We use the same three benchmark cases as those presented in Sec. IV of~\cite{kurtz_mixed-integer_2022}. For brevity, we do not write out the exact geometries since they are the same as~\cite{kurtz_mixed-integer_2022}.  We also skip the ``two-target reach-avoid'' case from their work because its specification is not supported by EvSTL. The first case, \textit{Narrow passage}, is shown in Fig.~\ref{fig:benchmark}-(a). The robot needs to reach one of the two green blocks while avoiding four obstacles (gray blocks) that are close to each other and form narrow passages. The STL specification is
$\spec=F_{[0,50]}(\pred^{0,1}_{\text{goal 1}}\vee \pred^{0,1}_{\text{goal 2}})\wedge G_{[0,50]}(\bigwedge_{i\in[1,4]}\pred^{0,1}_{\text{obstacle i}})$.}

\edit{
The second case, \textit{Multi-target}, is shown in Fig.~\ref{fig:benchmark}-(b). The robot needs to reach at least one of the two goal blocks for each pair of goals marked in blue, orange, green, purple, and red, while avoiding the central gray block. The STL specification is
$\spec=\bigwedge_{i\in[1,5]}(\bigvee_{j\in[1,2]} F_{[0,50]}\pred^{0,1}_{\text{goal i,j}}) \wedge G_{[0,50]}\pred^{0,1}_{\text{obstacle}}$.}

\edit{
The final case, \textit{Door puzzle}, is shown in Fig.~\ref{fig:benchmark}-(c). The robot needs to reach the green goal block while avoiding gray blocks. Between the robot and the goal are two red doors, each of which requires the robot to reach the corresponding blue area to obtain a key that opens the door. The STL specification is
$\spec=\bigwedge_{i\in[1,2]}(\pred^{0,1}_{\text{door i}} U_{[0,50]}\pred^{0,1}_{\text{key i}}) \wedge G_{[0,50]}(\bigwedge_{i\in[1,5]}\pred^{0,1}_{\text{obstacle i}}) \wedge F_{[0,50]}\pred^{0,1}_{\text{goal}}$.
}

\edit{
We compare the computational time, success rate, and robustness of the trajectories produced by our synthesizer and by stlpy. Our method uses a constant planning horizon of $\horizon=25$ and an update rate of 3 Hz, enabled by the integration of ROSI (Sec.~\ref{sec:parital}), whereas stlpy plans over the entire 50-second {specification horizon}. Both methods use a sampling period of 1.0 s and the double-integrator dynamics in Eq.~\ref{eq:dynamic}, with $|\vec{v}|_\infty < 1.0$ and $|\vec{a}|_\infty < 0.5$. Due to stlpy's computational cost and the deterministic feasibility of MICP, we run stlpy once per case and our method 30 times per case. 
}

\edit{
Tab.~\ref{tab:benchmark} summarizes the benchmark results. Robustness values for our method are reported as ``mean$\pm$standard deviation'' and are separated because not all runs are successful. For stlpy, we report two robustness values: the discrete robustness of the MICP solution at a 1-second sampling period, and, in the parenthesis, the robustness obtained by following the trajectory at 3 Hz, matching the sampling rate of our method for a fair comparison.
The results highlight the trade-off between fast, reactive planning (our method) and the completeness of MICP-based planning (stlpy). Our method computes an updated plan in 0.2 seconds, three to four orders of magnitude faster than stlpy, enabling reactivity to external events and dynamic objects. However, it provides neither completeness nor optimality guarantees for the solutions it finds. Example trajectories from both methods are shown in Fig.~\ref{fig:benchmark}, demonstrating solutions for all three benchmark tasks.
}


\begin{table}[!ht]
    \begin{center}
    \begin{tabular}{
        | m{3.5em} || m{4.5em} | m{5em} | m{4em} | m{5.5em} | 
    }
        \hline 
        Scenario & Solver & Comp. Time (s) & Success Rate ($\%$) & Robustness \\ 
        \hline \hline
        Narrow passage & This work (Success) & \textbf{0.16$\pm$0.05} & 100 & $0.40\pm0.00$ \\ 
        \hline 
        - & stlpy & $102.58$ & 100 & $0.40$ $(0.34)$ \\ 
        \hline \hline 
        Multi-target & This work (Success) & \textbf{0.19$\pm$0.04} & 86.67 & $0.23\pm0.11$ \\ 
        \hline 
        - & This work (Fail) & $0.14\pm0.00$ & - & $-1.65\pm1.16$ \\ 
        \hline
        - & stlpy & $2482.66$ & \textbf{100} & \textbf{0.50 (0.36)} \\ 
        \hline \hline 
        Door puzzle & This work (Success) & \textbf{0.10$\pm$0.02} & 83.33 & $0.21\pm0.09$ \\ 
        \hline 
        - & This work (Fail) & $0.10\pm0.05$ & - & $-1.58\pm3.34$ \\ 
        \hline
        - & stlpy & $2412.45$ & \textbf{100} & \textbf{0.40 (0.22)} \\ 
        \hline
    \end{tabular}
    \end{center}
    \caption{
    \edit{
    Computation time, success rate, and robustness score for benchmark scenarios
    }
    }
    \label{tab:benchmark}
\end{table}

\section{Discussion and Conclusions}
\label{sec:conclusion}

In this paper, we introduce a novel space-time robustness score for STL specifications, enabling users to emphasize spatial and/or temporal aspects at the per-predicate level. We compare how different robustness scores can capture nuances in how trajectories satisfy a specification.  
We also present a framework for applying this score to the control synthesis of EvSTL tasks and design robustness measures for finite-length robot plans, supporting receding horizon control. Finally, we demonstrate how emphasizing space versus space-time robustness can influence the robot’s decision-making and we compare our approach to other approaches in the literature.

\edit{
This work develops an EvSTL synthesizer with space-time robustness for a single agent; developing a decentralized controller that enables multiple agents to cooperate in satisfying a specification is an important direction for scaling the framework to multi-agent systems.
In addition, $\stconst,\stscale$ are currently user-defined constants for different parts of the specification. If additional information is available at runtime about whether delays or positional drift are more likely to occur, adapting these parameters based on such information could provide an advantage.
Other future directions include 
integrating space-time robustness with smooth robustness scores over temporal operators~\cite{lindemann_robust_2019, uzun_optimization_2024, mehdipour_generalized_2025} to enable gradient-descent-based solvers, 
integrating with weighted STL~\cite{mehdipour_specifying_2021} to assign preferences to the time intervals of temporal operators, 
}
extending the EvSTL syntax, semantics and control synthesis to support nested temporal operators (e.g., “eventually always stay in a goal location”), and demonstrating  these ideas on additional physical robots such as swarms and mobile manipulators.


\section*{Acknowledgment}
We used AI tools to assist with data visualization, experimental test procedures, and debugging. The writing was assisted by AI tools for grammar and fluency checks.

%
%

\bibliographystyle{IEEEtran}
\bibliography{IEEEabrv,cite}

\clearpage
\newpage


\end{document}